\pdfoutput=1
\documentclass[10pt,twocolumn,letterpaper]{article}
\usepackage[pagenumbers]{cvpr}

\usepackage{currfile} %

\usepackage{caption} %
\usepackage{microtype}

\expandafter\ifx\csname iflatexml\endcsname\relax\expandafter\newif\csname iflatexml\endcsname\fi
\iflatexml
\definecolor{accent}{HTML}{861F41}
\newcommand{\headfont}{}
\newcommand{\affiliations}[1]{}
\newcommand{\projectpage}[1]{}

\else
\usepackage{cuted}
\usepackage{tcolorbox}
\definecolor{titlebox}{HTML}{EFF1F4}
\definecolor{accent}{HTML}{861F41}
\IfFileExists{SourceSans3-Bold-tlf-ot1.tfm}{%
\pdfmapline{=SourceSans3-Bold-tlf-ot1 SourceSans3-Bold "AutoEnc_gjrb6nmy77onppa5rlasmreh5d ReEncodeFont" <[a_gjrb6n.enc <SourceSans3-Bold.pfb}
\pdfmapline{=SourceSans3-Regular-tlf-ot1 SourceSans3-Regular "AutoEnc_gjrb6nmy77onppa5rlasmreh5d ReEncodeFont" <[a_gjrb6n.enc <SourceSans3-Regular.pfb}
\DeclareFontFamily{OT1}{arxivsans}{}
\DeclareFontShape{OT1}{arxivsans}{m}{n}{<-> SourceSans3-Regular-tlf-ot1}{}
\DeclareFontShape{OT1}{arxivsans}{b}{n}{<-> SourceSans3-Bold-tlf-ot1}{}
\DeclareFontShape{OT1}{arxivsans}{bx}{n}{<-> ssub * arxivsans/b/n}{}
\newcommand{\headfont}{\fontencoding{OT1}\fontfamily{arxivsans}\selectfont}
}{%
  \usepackage{sourcesanspro}
  \newcommand{\headfont}{\sffamily}
}

\makeatletter
\newcommand{\affiliations}[1]{\gdef\arxiv@affiliations{#1}}
\newcommand{\projectpage}[1]{\gdef\arxiv@projectpage{#1}}
\RenewDocumentEnvironment{abstract}{+b}{\gdef\arxiv@abstract{#1}}{}
\def\@maketitle{%
  \newpage\null
  \begin{tcolorbox}[colback=titlebox,colframe=titlebox,boxrule=0pt,arc=9pt,left=15pt,right=15pt,top=13pt,bottom=11pt]
    {\raggedright\headfont\bfseries\fontsize{19}{22}\selectfont\@title\par}
    \vskip 9pt
    {\raggedright\headfont\bfseries\normalsize\@author\par}
    \vskip 5pt
    {\raggedright\normalsize\arxiv@affiliations\par}
    \vskip 11pt
    {\normalsize\noindent\ignorespaces\arxiv@abstract\par}
    \vskip 9pt
    {\noindent\small\begin{minipage}[c]{0.51\linewidth}\raggedright{\headfont\bfseries Project page:} \url{\arxiv@projectpage}\end{minipage}\hfill
\begin{minipage}[c]{0.47\linewidth}\raggedleft
  \raisebox{-0.5\height}{%
    \includegraphics[height=0.33in]{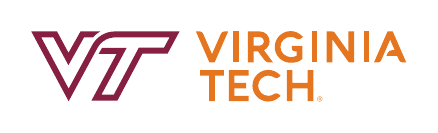}}%
  \hspace{10pt}%
  \raisebox{-0.5\height}{%
    \includegraphics[height=0.33in]{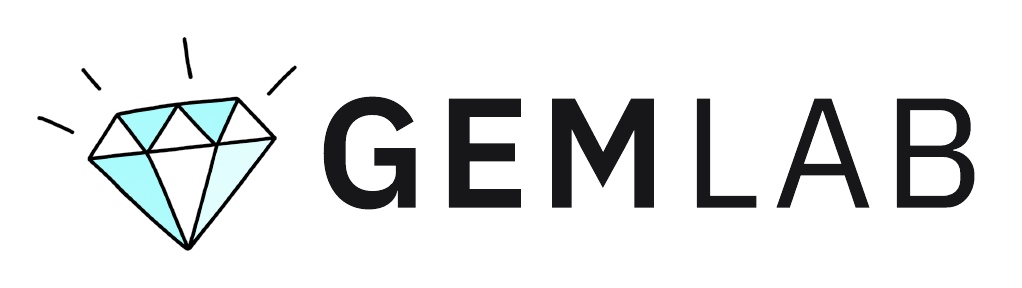}}%
\end{minipage}\par}
  \end{tcolorbox}
  \vskip 8pt
}
\def\cvprsection{\@startsection{section}{1}{\z@}{-12pt plus -2pt minus -2pt}{6pt}{\headfont\bfseries\large}}
\def\cvprsubsection{\@startsection{subsection}{2}{\z@}{-9pt plus -2pt minus -2pt}{4pt}{\headfont\bfseries\normalsize}}
\def\cvprsubsubsection{\@startsection{subsubsection}{3}{\z@}{-6pt plus -2pt minus -2pt}{3pt}{\headfont\bfseries\small}}
\makeatother
\DeclareCaptionFont{sansbold}{\renewcommand{\textbf}[1]{{\headfont\bfseries ##1}}}
\DeclareCaptionLabelFormat{sans}{{\headfont\bfseries #1 #2}}
\fi

\usepackage{algorithm}
\usepackage{algorithmic}
\usepackage[pagebackref,breaklinks,colorlinks,allcolors=accent]{hyperref}
\usepackage[dotinlabels]{titletoc}
\hypersetup{
    pdftitle={RankGPO: Efficient Reward Alignment for Video Flow Models via Listwise Ranking},
    pdfauthor={Connor Dunlop, Pinar Yanardag}
}

\title{RankGPO: Efficient Reward Alignment for Video Flow Models via Listwise Ranking}
\iflatexml
\author{Connor Dunlop, Pinar Yanardag \\ Virginia Tech}
\else
\author{Connor Dunlop, Pinar Yanardag}
\affiliations{Virginia Tech}
\fi
\projectpage{https://rankgpo.github.io}

\begin{document}

\begin{abstract}
Group Relative Policy Optimization (GRPO) has driven remarkable progress in aligning large language models, but extending it to video diffusion models remains a severe bottleneck. The most efficient video samplers are flow-matching models built on deterministic ODE-based generative processes, and this determinism fundamentally conflicts with the stochastic sampling that GRPO's policy-gradient framework requires. Existing work bridges the gap through ODE-to-SDE conversion, transforming the deterministic ODE into an equivalent SDE to inject the noise GRPO needs, but the resulting samplers are inefficient and converge slowly. We propose a groupwise policy optimization algorithm that directly learns from the relative ranking among samples drawn from the same prompt. Intuitively, the model is trained to rank: samples favored by the reward model should incur lower flow-matching velocity prediction error, and a cross-entropy between the reward-induced and model-induced ranking distributions over each group provides a smooth, differentiable objective that enforces this. Since the method does not need stochastic policy-gradient rollouts, it preserves the efficient deterministic ODE sampler throughout training, leading to substantially faster convergence. On video generation benchmarks, this approach requires far fewer GPU-hours than SDE-based GRPO baselines while achieving superior performance on both in-domain and out-of-domain metrics.

\end{abstract}

\maketitle
\section{Introduction}

Flow matching \cite{liu2022flow,esser2024scaling} has emerged as the dominant paradigm for video generation \cite{kong2024hunyuanvideo,wan2025wan,chen2025sana}, offering compelling advantages over traditional diffusion-based approaches. Rather than reversing a stochastic noising process, flow matching models learn a deterministic velocity field that transports noise to data along straight probability paths, enabling high-quality video synthesis with fewer sampling steps and a simpler, more stable training objective. This efficiency, combined with strong empirical performance, has driven rapid adoption across state-of-the-art video generators \cite{wan2025wan, kong2024hunyuanvideo}.  Yet generated videos still suffer from poor visual quality, unnatural motion, and weak prompt adherence, making alignment with human preferences and quality objectives a central open problem.

A natural approach is reinforcement learning: methods like GRPO \cite{shao2024deepseekmath} have driven remarkable progress in language models and image generation by directly optimizing reward signals derived from human preferences or quality metrics \cite{guo2025deepseek,xue2025dancegrpo,liu2025flow}. However, applying these methods to video flow models  runs into a fundamental conflict. RL requires the policy to explore different actions and learn from the resulting differences in reward. In contrast, flow matching follows a deterministic ODE that produces a single trajectory per noise initialization, lacking the stochastic denoising transitions required
by conventional GRPO. Prior work bridges this gap by converting the deterministic ODE into an equivalent SDE at training time \cite{liu2025flow,xue2025dancegrpo}, injecting Gaussian noise at each denoising step to recover the exploration GRPO needs. But the resulting SDE-based samplers abandon the efficient ODE trajectories flow matching was built around, converging slowly and making reward-based alignment prohibitively expensive, a cost that is especially significant in video generation where each rollout traverses larger latents and longer denoising trajectories than in the image setting.

In this paper, we take a different route from standard policy-gradient GRPO: we reformulate RL-based alignment as a ranking problem over groups of generated videos. We use a ListNet-style \cite{cao2007learning} ranking loss that converts reward-derived advantages into a soft target distribution over each group and trains the policy so that the distribution induced by its velocity prediction errors matches this target. Intuitively, the model learns to rank: videos preferred by the reward model should incur lower velocity prediction error, and a cross-entropy between the reward-induced and model-induced distributions provides a smooth, differentiable signal that enforces this without requiring stochastic denoising transitions. This design lets us keep the deterministic ODE samplers throughout training while still benefiting from reward-based alignment. Our contributions are as follows:

\begin{figure*}[t]
    \centering
    \includegraphics[width=\textwidth]{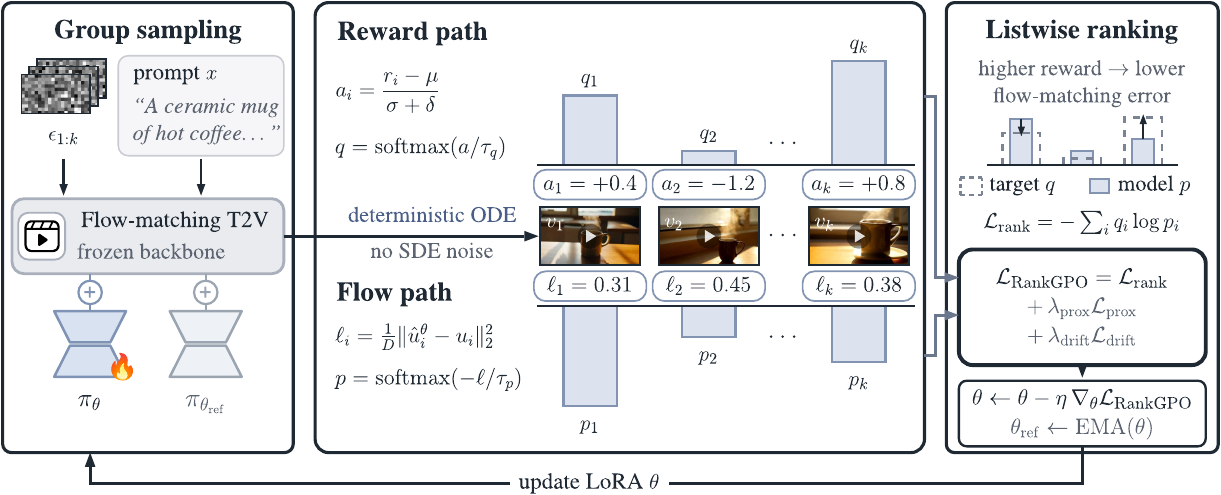}
    \caption{Overview of \texttt{RankGPO}.
    The reward path converts per-head scores into a target ranking $q_i$;
    the flow path converts negated flow-matching errors into a model ranking
    $p_i$. The core ranking term minimizes Eq.~\ref{eq:rank_full}.}
    \label{fig:method}
\end{figure*}

\begin{itemize}
 \item We propose \texttt{RankGPO}, a groupwise policy optimization algorithm that recasts reward alignment as a group-level listwise ranking problem trained with a ListNet-style cross-entropy over flow-matching errors.

 \item Since \texttt{RankGPO} requires no ODE-to-SDE conversion, it trains under the unmodified deterministic ODE sampler, substantially reducing training compute by up to 20$\times$ compared to SDE-based RL baselines.

  \item We publicly release our code to facilitate reproducibility and future research.

\end{itemize}

 \section{Related Work}

\noindent \textbf{GRPO for flow-matching visual generation.} A growing body of work adapts Group Relative Policy Optimization to align flow-matching image and video generators with reward signals. Flow-GRPO~\cite{liu2025flow} was the first to integrate online RL into flow matching, introducing an ODE-to-SDE conversion that transforms the deterministic flow into an equivalent stochastic process whose marginals match the original model, enabling the stochastic exploration that policy-gradient RL requires. DanceGRPO~\cite{xue2025dancegrpo} extends this paradigm to a unified framework spanning both diffusion models and rectified flows, scaling GRPO across multiple foundation models and reward signals. Its applicability to video flow models makes it the de facto baseline for RL-based alignment of text-to-video generation. While effective, both methods inherit the inefficiency of stochastic sampling: every training step requires SDE-based rollouts over many denoising steps, and convergence is slow.

\noindent \textbf{Improving the efficiency of flow-based GRPO.} Several recent works seek to reduce this cost while remaining within the policy-gradient framework. MixGRPO~\cite{li2025mixgrpo} introduces a sliding window that confines SDE sampling and gradient updates to a subset of denoising steps while using ODE sampling outside the window. BranchGRPO~\cite{li2025branchgrpo} restructures the rollout into a branching tree with shared prefixes and depth-wise advantages, amortizing computation across the group and converting sparse terminal rewards into dense step-level signals. TAGRPO~\cite{wang2026tagrpo} targets the image-to-video setting by augmenting GRPO with a trajectory-alignment objective that contrasts high and low reward denoising trajectories. While each of these improves over vanilla SDE-based GRPO, all three retain stochastic sampling at training time in some form, either through partial-window SDEs, branching SDE rollouts, or reward-contrasted trajectory-level alignment over SDE-sampled paths, and therefore inherit the convergence dynamics of policy-gradient RL.

\noindent \textbf{Deterministic alignment for image generation.} Beyond efficiency improvements to SDE-based GRPO, recent image-generation methods have explored avoiding the ODE-to-SDE conversion. Neighbor-GRPO~\cite{he2025neighbor} builds local bundles of deterministic ODE trajectories via initial-noise perturbations and updates an anchor trajectory relative to higher and lower reward neighbors. DGPO~\cite{luo2025reinforcing} adapts direct preference optimization to groups by separating ODE-generated samples into higher and lower reward sets and optimizing their relative preference directly. However, both methods are primarily developed for image generation and do not address the added computational cost or temporal structure of video flow models. They also rely on contrastive or preference-style high vs low comparisons, leaving open how to exploit full group rankings in deterministic ODE-based video generation.

\noindent \textbf{Reward-induced distribution matching.} InfoNCA \cite{infonca} performs offline alignment of autoregressive language models by matching reward and likelihood-ratio induced distributions, while SDPO \cite{sdpo} extends this formulation to discrete diffusion using stepwise posterior ratios. RankGPO targets a distinct setting: online alignment of deterministic continuous flow-matching video models, where likelihood and posterior ratios are not directly available.

\section{Methodology}

Our goal is to fine-tune a pretrained text-to-video model so that its generations are better aligned with one or more reward signals capturing properties such as visual quality, motion realism, and prompt fidelity. Directly optimizing absolute reward values in this setting is challenging: reward heads are typically noisy and miscalibrated relative to one another, and reward-driven gradients can destabilize the underlying flow-matching dynamics over the course of training. We instead cast reward-driven fine-tuning as a within-group ranking problem. For each prompt, we sample a group of candidate videos, convert their reward scores into relative advantages, and train the policy to match the resulting target ranking through a listwise preference objective defined on flow-matching errors. This formulation captures the comparative structure of the reward signal independent of absolute scale, and naturally accommodates multiple reward heads through advantage-level combination. An overview of the \texttt{RankGPO} training pipeline is shown in Figure~\ref{fig:method}, and the full optimization procedure is provided in Algorithm~\ref{alg:RankGPO} in the appendix.

\begin{figure*}[p]
    \centering
    \includegraphics[width=0.98\textwidth]{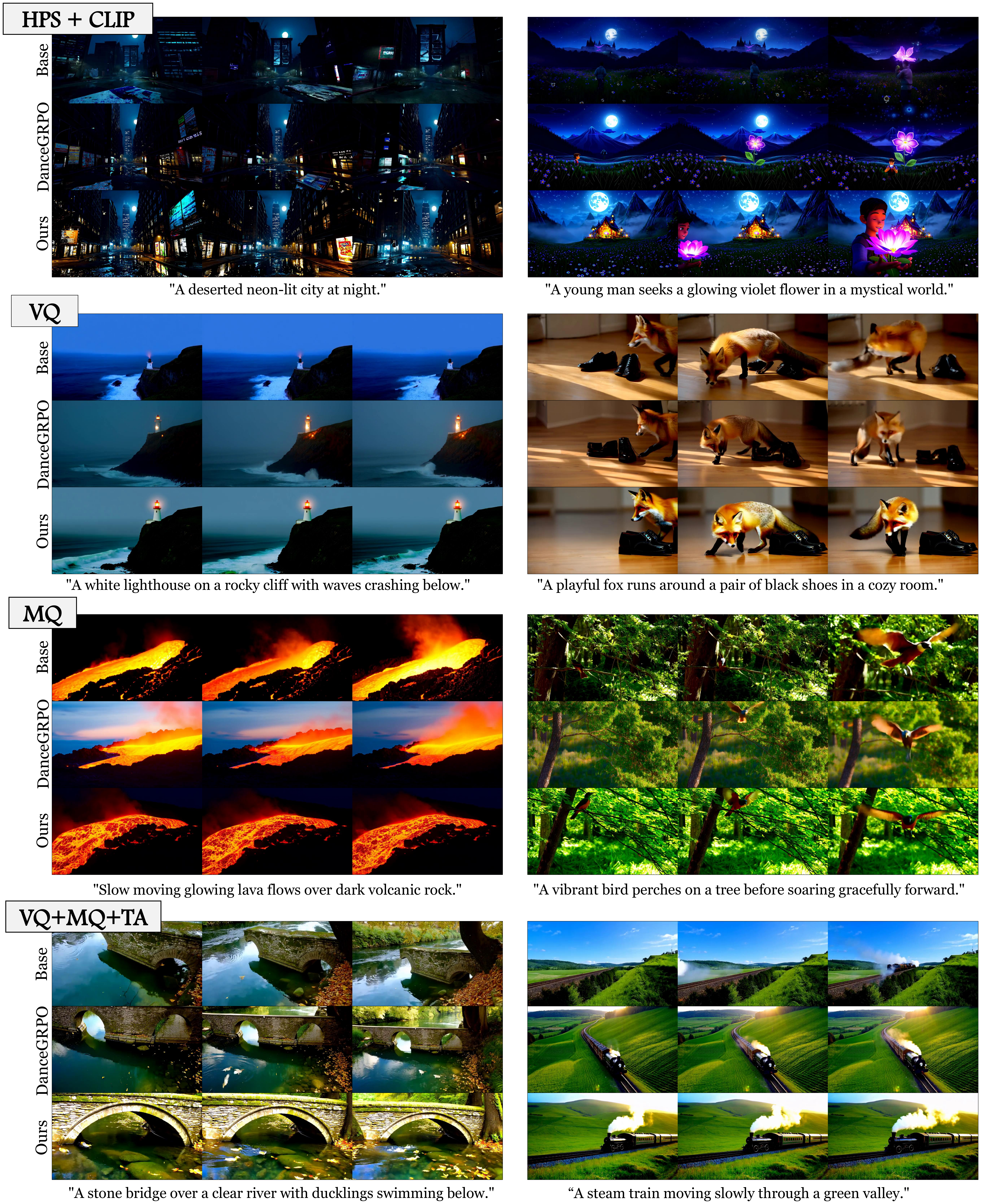}
\caption{Qualitative comparison across training objectives. Frames from Wan2.1, DanceGRPO, and RankGPO under each objective. Across prompts, \texttt{RankGPO} produces sharper textures and stronger scene composition under VQ training, more coherent and physically plausible motion under MQ training, and the combined VQ+MQ+TA objective yields balanced improvements across all axes simultaneously.}
    \label{fig:qual_comp}
\end{figure*}

We build on a pretrained text-to-video flow-matching model \cite{wan2025wan} and parameterize both a trainable policy $\pi_\theta$ and a reference policy $\pi_{\theta_{\mathrm{ref}}}$ as LoRA adapters \cite{hu2021lora} on top of the same frozen backbone. For each prompt $x$, we sample a group of $k$ candidate videos $\{v_i\}_{i=1}^k$ using $k$ independently sampled noise initializations from the current policy $\pi_\theta$. Each candidate $v_i$ is then evaluated by a collection of reward heads $\{R_m\}_{m=1}^M$, producing per-head scores $r_i^{(m)} = R_m(v_i,x)$. Rather than using these raw rewards directly, we convert them into within-group relative advantages by standardizing each reward head across the $k$ samples for the same prompt,
\begin{equation}
a_i^{(m)} = \frac{r_i^{(m)} - \mu^{(m)}}{\sigma^{(m)}+\delta}
\end{equation}
where $\mu^{(m)}$ and $\sigma^{(m)}$ denote the mean and standard deviation of reward head $m$ over the sampled group, and $\delta$ is a small numerical stabilizer. We then combine the resulting per-head advantages using normalized reward coefficients.
\begin{equation}
a_i = \sum_{m=1}^M{\tilde{c}_ma_i^{(m)}}, \qquad \tilde{c}_m = \frac{c_m}{\sum_{m'=1}^M{c_{m'}}{}}
\label{eq:adv_comb}
\end{equation}
where $c_m$ is the coefficient associated with reward head $m$. After combining reward heads, we renormalize the resulting advantages within each sampled group so that the final advantages remain centered and comparable across prompts. This yields a single scalar advantage $a_i$ for each sample that reflects its relative preference within the group while preserving contributions from multiple reward signals.

\subsection{Listwise Group Policy Optimization}
To train the policy from these relative preferences, we cast each sampled group as a listwise ranking problem. Intuitively, the combined advantages $\{a_i\}_{i=1}^k$ specify a soft target ranking over the $k$ candidates, with larger advantages indicating samples should be ranked more favorably. We then optimize the policy using a ListNet-style objective \cite{cao2007learning} that aligns the model's induced ranking over the sampled videos with this reward-defined target ranking.

We convert the combined advantages into a target distribution over the sampled group,
\begin{equation}
q_i=\frac{e^{a_i/\tau_q}}{\sum_{j=1}^ke^{a_j/\tau_q}}
\label{eq:target_dist}
\end{equation}
We then define policy scores from the model's flow-matching errors, so that samples with lower flow-matching loss receive higher ranking scores. Concretely, let $z_i$ denote the clean latent corresponding to candidate video $v_i$. For each sampled group, we sample a single flow timestep $t$ and Gaussian noise $\epsilon \sim \mathcal{N}(0, I)$, shared across the $k$ candidates in the group. We then form a noisy latent $\tilde{z}_i$ along the flow trajectory between $z_i$ and $\epsilon$, with associated velocity target $u_i$. Both the reference policy $\pi_{\theta_{\mathrm{ref}}}$ and trainable policy $\pi_{\theta}$ are then evaluated on the same noisy latent $\tilde{z}_i$, producing velocity predictions $\hat{u}_i^{\mathrm{ref}}$ and $\hat{u}_i^{\theta}$, respectively. We define the associated flow-matching errors as mean-squared errors with respect to the target velocity,
\begin{equation}
\ell_i^\theta = \frac{1}{D}\left\|\hat u_i^\theta - u_i\right\|_2^2,
\qquad
\ell_i^{\mathrm{ref}} = \frac{1}{D}\left\|\hat u_i^{\mathrm{ref}} - u_i\right\|_2^2,
\end{equation}

\begin{table*}[t]
\centering

\small
\begin{tabular}{l|cccc|cccc|cccc}
\toprule
 & \multicolumn{4}{c|}{HPS+CLIP} 
 & \multicolumn{4}{c|}{VQ} 
 & \multicolumn{4}{c}{MQ} \\
Method 
& HPS & VQ & MQ & CLIP-T
& HPS & VQ & MQ & CLIP-T
& HPS & VQ & MQ & CLIP-T \\
\midrule
Wan2.1
& 0.223 & 2.299 & 0.541 & 0.688
& 0.223 & 2.299 & 0.541 & 0.688
& 0.223 & 2.299 & 0.541 & 0.688 \\

DanceGRPO
& 0.249 & \textbf{2.839} & 0.712 & 0.691
& 0.219 & 2.916 & 0.812 & 0.690
& 0.226 & 2.633 & 0.838 & 0.688 \\

Ours
& \textbf{0.271} & 2.756 & \textbf{0.791} & \textbf{0.696}
& \textbf{0.237} & \textbf{3.424} & \textbf{1.137} & \textbf{0.692}
& \textbf{0.231} & \textbf{2.960} & \textbf{1.433} & 0.688 \\
\bottomrule
\end{tabular}
\caption{Main results across HPS+CLIP, VQ and MQ. Each block corresponds to a different reward configuration used during training. \texttt{RankGPO}   outperforms DanceGRPO on in-domain rewards and preserves out-of-domain quality. Best results in each column are in bold.}
\label{tab:main_results}
\end{table*}

where $D$ is the number of elements in the velocity tensor. Lower values of $\ell_i^\theta$ therefore indicate that the policy assigns a more accurate velocity prediction for sample $i$. We use the negative flow-matching error directly as the ranking score, $s_i = -\ell_i^\theta$, so that samples with lower velocity prediction error receive higher model scores. We define the model distribution as
\begin{equation}
p_i=\frac{e^{s_i/\tau_p}}{\sum_{j=1}^ke^{s_j/\tau_p}}
\end{equation}
where $\tau_q$ and $\tau_p$ are tunable temperature parameters determining the sharpness of the target and model distributions.  The core listwise term is then the cross-entropy:
\begin{equation}
\mathcal{L}_{\mathrm{rank}}=-\sum_{i=1}^kq_i \log p_i
\label{eq:rank_full}
\end{equation}

\begin{figure*}[ht]
  \centering
  \includegraphics[width=\textwidth]{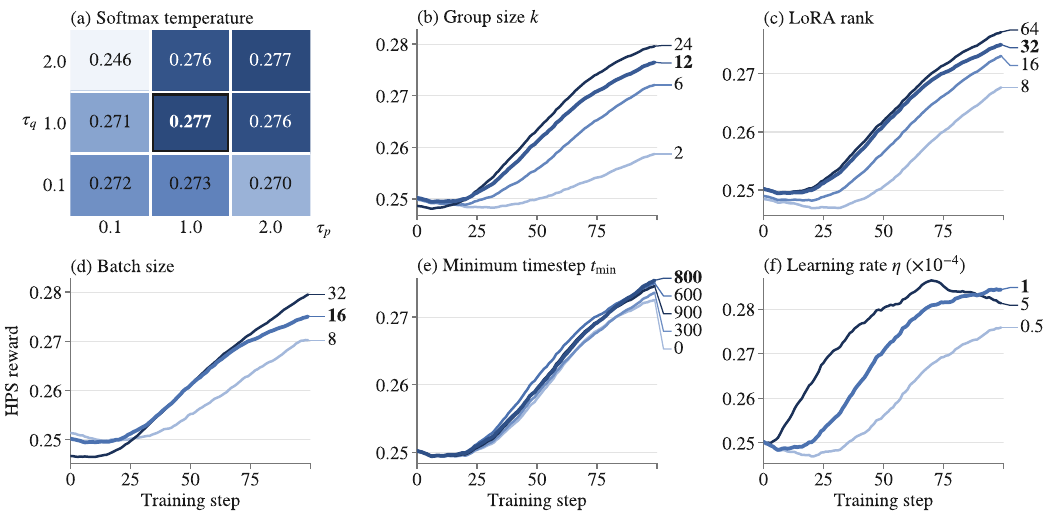}
  \caption{Hyperparameter sensitivity. (a) Heatmap of final HPS rewards across softmax temperature combinations. (b--f) Reward curves under sweeps over group size, LoRA rank, batch size, minimum sampled flow timestep, and learning rate. \texttt{RankGPO} is robust across reasonable ranges of these settings.}
  \label{fig:ablation}
\end{figure*}

To stabilize policy updates throughout optimization, we augment the ranking objective with two regularizers operating in complementary spaces: one acting on raw velocity predictions and one acting on the resulting flow-matching errors. The first is a velocity-space proximity term that penalizes deviations between the policy and reference velocity predictions evaluated on the same noisy latents,
\begin{equation}
\mathcal{L}_{\mathrm{prox}} = \frac{1}{k}\sum_{i=1}^{k} \frac{1}{D}\left\| \hat u_i^\theta - \hat u_i^{\mathrm{ref}} \right\|_2^2.
\label{eq:prox}
\end{equation}
This term keeps the policy's velocity predictions close to those of the reference and provides a soft trust region throughout training, preserving the generative capabilities of the base model under reward-driven updates. The second is a one-sided drift penalty defined directly in loss space, which discourages increases in the group-mean flow-matching error relative to the reference. Let
\begin{equation}
\bar\ell^\theta = \frac{1}{k}\sum_{i=1}^{k} \ell_i^\theta, \qquad \bar\ell^{\mathrm{ref}} = \frac{1}{k}\sum_{i=1}^{k} \ell_i^{\mathrm{ref}}
\end{equation}
denote the within-group mean errors of the policy and reference. We define: 
\begin{equation}
\mathcal{L}_{\mathrm{drift}} = \frac{1}{\beta}\,\mathrm{softplus}\!\left( \beta \cdot (\bar\ell^\theta - \bar\ell^{\mathrm{ref}}) \right),
\label{eq:drift}
\end{equation}
where $\beta$ controls the sharpness of the smooth one-sided activation. Operating on the group-mean error preserves the ranking objective's freedom to differentiate among samples within a group, while the asymmetric activation directs optimization pressure toward improving overall sample quality and leaves improvements unconstrained.

The complete training objective combines the ranking term with the two regularizers,
\begin{equation}
\mathcal{L}_{\mathrm{RankGPO}} = \mathcal{L}_{\mathrm{rank}} + \lambda_{\mathrm{prox}}\,\mathcal{L}_{\mathrm{prox}} + \lambda_{\mathrm{drift}}\,\mathcal{L}_{\mathrm{drift}},
\label{eq:final_loss}
\end{equation}
where $\lambda_{\mathrm{prox}}, \lambda_{\mathrm{drift}} \geq 0$ are coefficients controlling the strength of each regularizer.

This objective trains the policy to match the full within-group preference structure induced by the reward signal. Aligning the policy's predicted distribution over sampled videos with the target distribution derived from normalized advantages encourages the velocity field to assign lower flow-matching error to relatively preferred candidates within each prompt-conditioned group and away from less preferred alternatives. Consequently, optimization is carried out in terms of relative ranking, allowing the learning signal to capture comparative quality and the reward-defined ordering among samples instead of relying solely on absolute reward values.

\section{Experiments}
\label{sec:experiments}

We evaluate \texttt{RankGPO} on text-to-video generation, comparing against the base model and a strong RL-based alignment baseline across various training objectives constructed from different combinations of reward heads.%

\subsection{Experimental Setup}

\noindent \textbf{Backbones.} We instantiate \texttt{RankGPO} on top of two pretrained text-to-video flow-matching models: Wan2.1 \cite{wan2025wan}, our primary backbone for all main experiments and ablations, and SANA-Video \cite{chen2025sana}, used to assess backbone-agnostic behavior. In both cases the policy $\pi_\theta$ and reference policy $\pi_{\theta_{\mathrm{ref}}}$ are realized as LoRA adapters over a shared frozen backbone.

\begin{table}[t]

\centering
\small
\begin{tabular}{l|cc|cc}
\toprule
 & \multicolumn{2}{c|}{HPS+CLIP} & \multicolumn{2}{c}{VQ+MQ+TA} \\
Method 
& GPU-Hours & Steps
& GPU-Hours & Steps \\
\midrule
DanceGRPO
& 102.22 & 1000
& 74.17 & 500\\

Ours
& \textbf{5.11} & \textbf{200}
& \textbf{18.75} & \textbf{150} \\
\bottomrule
\end{tabular}
\caption{Training compute. \texttt{RankGPO} reduces training compute by 20× on HPS+CLIP and 4× on VQ+MQ+TA.}
\label{tab:compute_cost}
\end{table}

\begin{table}[t]
\centering
\small

\begin{tabular}{l|ccccc}
\toprule
& \multicolumn{5}{c}{VQ+MQ+TA} \\
Method
& HPS & VQ & MQ & TA & CLIP-T \\
\midrule
Wan2.1
& 0.223 & 2.299 & 0.541 & 4.683 & 0.688 \\

DanceGRPO
& 0.232 & 2.956 & 0.896 & 4.789 & 0.692 \\

Ours
& \textbf{0.243}
& \textbf{3.304}
& \textbf{1.174}
& \textbf{4.984}
& \textbf{0.693} \\
\bottomrule
\end{tabular}

\caption{Main results on the combined VQ+MQ+TA objective. \texttt{RankGPO} improves all three rewards simultaneously. Best in bold.}
\label{tab:vqmqta}

\end{table}

\noindent \textbf{Baselines.} We compare against (i) the unaligned pretrained backbone (\textbf{Wan2.1} / \textbf{SANA-Video}) and (ii) \textbf{DanceGRPO} \cite{xue2025dancegrpo}, a state-of-the-art SDE-based GRPO method that performs RL alignment on flow-matching video models via ODE-to-SDE conversion. All methods are trained from the same backbone using identical reward heads and evaluation prompts. We additionally compare against BranchGRPO \cite{li2025branchgrpo} and DGPO \cite{luo2025reinforcing}, which we adapt to video generation, under matched compute budgets in Appendix~\ref{app:baselines}.

\noindent \textbf{Reward heads and training objectives.} We experiment with frame-based reward signals from human preference scoring (HPS) \cite{wu2023human} and CLIP-based text-image alignment \cite{radford2021learning}, as well as VideoAlign \cite{liu2025improving}, a video reward model that decomposes video quality into three complementary heads: visual quality (VQ), motion quality (MQ), and text alignment (TA). To probe \texttt{RankGPO}'s behavior under varied alignment goals, we train under multiple reward configurations: \textbf{HPS+CLIP}, \textbf{VQ}, \textbf{MQ}, and the combined \textbf{VQ+MQ+TA} objective. The HPS+CLIP setting captures frame-level preference and prompt-alignment signals, the single-head VideoAlign settings isolate behavior along overall visual and motion quality, and the combined VQ+MQ+TA setting tests multi-reward aggregation through advantage-level combination (Eq.~\ref{eq:adv_comb}). We report single-head TA optimization results in Appendix~\ref{app:ta}.

\noindent \textbf{Evaluation metrics.} We report five metrics: HPS, VQ, MQ, TA, and CLIP-T. Critically, in each training configuration only a subset of these metrics is in-domain (used as a reward signal during training); the others serve as out-of-domain probes that measure whether reward gains transfer to broader notions of quality or instead reflect reward hacking on a single axis. For evaluation, we sample 180 prompts from VBench-2.0 \cite{zheng2025vbench}, 10 from each of 18 categories, leading to 180 total videos. All videos are evaluated at full $832\times480\times81$ resolution.

\begin{table*}[t]
\centering
\begin{tabular}{lcccc}
\toprule
\textbf{Method} & 
\textbf{Overall Preference} & 
\textbf{Prompt Alignment} & 
\textbf{Visual Quality} & 
\textbf{Motion Quality} \\
\midrule
Wan2.1    & 19.67\% & 14.33\% & 17.67\% & 23.00\% \\
DanceGRPO & 26.67\% & 23.67\% & 23.67\% & 26.33\% \\
Ours      & \textbf{53.67\%} & \textbf{62.00\%} & \textbf{58.67\%} & \textbf{50.67\%} \\
\bottomrule
\end{tabular}
\caption{User study win rates from three-way video comparisons. \texttt{RankGPO} is selected most often for overall preference, prompt alignment, visual quality, and motion quality.}\
\label{tab:user study}
\end{table*}

\begin{table*}[!t]
\centering
\small
\begin{tabular}{l|ccccc|ccccc}
\toprule
 & \multicolumn{5}{c|}{HPS+CLIP} 
 & \multicolumn{5}{c}{VQ+MQ+TA} \\
Method 
& HPS & VQ & MQ & TA & CLIP-T
& HPS & VQ & MQ & TA & CLIP-T \\
\midrule
SANA-Video
& 0.262 & 3.686 & 0.964 & 5.437 & 0.701
& 0.262 & 3.686 & 0.964 & 5.437 & 0.701 \\

Ours
& \textbf{0.273} & \textbf{3.980} & \textbf{1.077} & \textbf{5.549} & \textbf{0.704}
& \textbf{0.272} & \textbf{4.279} & \textbf{1.242} & \textbf{5.455} & 0.701 \\
\bottomrule
\end{tabular}
\caption{Backbone generalization (SANA-Video). 
\texttt{RankGPO} generation quality across both reward configurations.}
\label{tab:sana_results}
\end{table*}

\begin{table}[t]
\centering
\small
\begin{tabular}{l|cccc}
\toprule
Method & HPS & VQ & MQ & CLIP-T \\
\midrule
Wan2.1 & 0.223 & 2.299 & 0.541 & 0.688 \\
$\mathcal{L}_{\mathrm{rank}}$ & 0.090 & 2.668 & 0.730 & 0.589 \\
+ $\mathcal{L}_{\mathrm{prox}}$ & 0.236 & 3.094 & 0.729 & 0.693 \\
+ $\mathcal{L}_{\mathrm{drift}}$ (Ours) & \textbf{0.236} & \textbf{3.217} & \textbf{1.085} & \textbf{0.694} \\
\bottomrule
\end{tabular}
\caption{Regularization ablation. $\mathcal{L}_{\mathrm{rank}}$ alone can hurt auxiliary metrics; $\mathcal{L}_{\mathrm{prox}}$ restores fidelity, and $\mathcal{L}_{\mathrm{drift}}$ adds further gains.}
\label{tab:reg_ablation}
\end{table}

\noindent \textbf{Implementation details.} Unless otherwise noted, we instantiate \texttt{RankGPO} on Wan2.1 \cite{wan2025wan} and sample groups of 12 candidates per prompt with the deterministic flow-matching ODE sampler. We train LoRA adapters with rank 32 and update $\theta_{\mathrm{ref}}$ by EMA with decay 0.95. Training prompts are sampled from a filtered subset of VidProM \cite{wang2024vidprom,xue2025dancegrpo}. For VideoAlign experiments, training rollouts are sampled at $320\times480\times25$ resolution. For HPS+CLIP experiments, training rollouts are sampled at $512\times512\times1$, as neither
reward requires temporal information. Unless otherwise specified, we use 10 inference steps, guidance scale 5.0 with CFG active for the first 3 denoising steps, and temperatures $\tau_p=\tau_q=1.0$. Similar to DGPO \cite{luo2025reinforcing}, we restrict optimization to high-noise timesteps to focus on global structure. We set $t_{\min}=800$ while retaining the full inference trajectory. For VideoAlign, we apply regularization using coefficients $\lambda_{\mathrm{prox}}=0.05$ and $\lambda_{\mathrm{drift}}=0.30$. We set $\beta=50.0$ in the drift penalty so that it acts as a near-hard gate, penalizing increases in group-mean flow-matching error while leaving the ranking objective in full control of improvements. VideoAlign experiments are trained for 150 steps and HPS experiments for 200 steps using 2 H200 GPUs. For DanceGRPO, we use the authors’ default hyperparameter settings while matching the training resolution and number of inference steps used by \texttt{RankGPO}. Complete implementation details, hyperparameters, and evaluation protocols are provided in Appendix~\ref{app:experimental_details}, with full qualitative prompts and videos available on the project page. Our configurations are selected based on the ablations presented below and in Appendix~\ref{app:ablations}.

\subsection{Main Results}
\label{sec:main_results}

\noindent \textbf{Quantitative comparison.} Tables~\ref{tab:main_results} and~\ref{tab:vqmqta} report performance across four training objectives on Wan2.1. \texttt{RankGPO} outperforms DanceGRPO on the in-domain reward in every configuration, often by a substantial margin: under VQ training, \texttt{RankGPO} improves visual quality from $2.916 \to 3.424$ and under MQ training, motion quality improves from $0.838 \to 1.433$.
Improvements transfer to out-of-domain metrics as well, indicating that the listwise objective shapes generations along the reward axis without sacrificing other quality dimensions. Under the combined VQ+MQ+TA, \texttt{RankGPO} simultaneously improves all three constituent rewards over both the base model and DanceGRPO, demonstrating that advantage-level reward combination scales to multi-reward optimization.

\noindent \textbf{Qualitative comparison.} 
Figure~\ref{fig:qual_comp} provides side-by-side visual 
comparisons across four training objectives. Across 
prompts, \texttt{RankGPO} produces sharper textures and 
more coherent scene composition under VQ training, 
more dynamic and plausible motion under MQ training, 
and balanced improvements in visual quality, motion 
quality, and prompt alignment under the combined 
VQ+MQ+TA objective.

\noindent \textbf{Compute Efficiency.} A central motivation for \texttt{RankGPO} is that it removes the need for stochastic SDE sampling during training, allowing the model to retain the efficient deterministic ODE sampler. Table~\ref{tab:compute_cost} quantifies the resulting compute savings. In the HPS+CLIP setting, DanceGRPO requires $102.22$ GPU-hours over $1000$ steps, whereas \texttt{RankGPO} converges in $5.11$ GPU-hours over $200$ steps, a roughly $20\times$ reduction in total compute. In the more challenging VQ+MQ+TA setting, \texttt{RankGPO} retains a $4\times$ speedup ($18.75$ vs.\ $74.17$ GPU-hours). Together with the results in Table~\ref{tab:main_results}, this establishes that \texttt{RankGPO} achieves stronger reward alignment while requiring substantially less training compute than SDE-based RL methods. These savings stem from both reduced optimization cost and faster convergence, with comparable rollout costs between the two methods (see Appendix~\ref{app:compute_breakdown}).

\noindent \textbf{Generalization to Other Backbones.} To verify that the gains are not specific to Wan2.1, we apply \texttt{RankGPO} to SANA-Video under both the HPS+CLIP and VQ+MQ+TA objectives, leaving all other settings fixed (Table~\ref{tab:sana_results}). \texttt{RankGPO} 
improves generation quality under both configurations,
demonstrating its applicability to alternative
flow-matching video models.

\noindent \textbf{User Study.} We conducted a user study on Prolific with 30 participants comparing videos from Wan2.1, DanceGRPO, and \texttt{RankGPO}. For each prompt, participants selected the best video for overall preference, prompt alignment, visual quality, and motion quality. As shown in Table~\ref{tab:user study}, \texttt{RankGPO} achieves the highest win rate across all four criteria. Full details are provided in Appendix~\ref{app:user_study}.

\subsection{Ablations}
\label{sec:ablations}

\noindent \textbf{Ablation on Regularization.} Table~\ref{tab:reg_ablation} ablates the two regularizers in our objective on the VQ training setting for 100 steps. Training with the ranking term $\mathcal{L}_{\mathrm{rank}}$ alone can overemphasize the ranking signal: HPS drops to $0.090$ and CLIP-T falls to $0.589$, while VQ rises only modestly. This suggests that an unconstrained listwise objective can satisfy the within-group ranking by degrading absolute generation quality. Adding the velocity-space proximity term $\mathcal{L}_{\mathrm{prox}}$ (Eq.~\ref{eq:prox}) restores generation quality and substantially improves most metrics, providing a soft trust region around the reference policy. Finally, adding the one-sided drift penalty $\mathcal{L}_{\mathrm{drift}}$ (Eq.~\ref{eq:drift}) yields further gains across VQ and MQ simultaneously, validating its role in directing optimization pressure toward improving rather than degrading sample quality.

\noindent \textbf{Reward–fidelity tradeoff over training.}
We further examine how \texttt{RankGPO}'s behavior evolves with training in Appendix~\ref{app:training_steps}. As steps increase from $0$ to $250$, in-domain VQ rises monotonically from $2.299 \to 3.792$ and MQ from $0.541 \to 1.402$, with HPS and CLIP-T also improving up to $150$ steps. Beyond this point, continued reward optimization begins to trade off against fidelity: CLIP-T slightly decreases from $0.692 \to 0.687$ at $250$ steps. We adopt $150$ steps as the default, which balances reward gains against preservation of out-of-domain quality. Notably, this tradeoff regime is reached with far fewer steps than required by SDE-based RL.

\noindent \textbf{Hyperparameter sensitivity.}
Figure~\ref{fig:ablation} reports a fine-grained sweep over six hyperparameters: softmax temperature, group size, LoRA rank, batch size, minimum sampled flow timestep, and learning rate. \texttt{RankGPO} is robust across reasonable ranges of these settings. Larger group sizes, batch sizes, and LoRA ranks improve rewards with diminishing returns and increased compute. Overly sharp softmax distributions can destabilize training, while $\tau_q=\tau_p=1.0$ achieves the best overall performance. Higher minimum timesteps improve rewards by focusing optimization on the high-noise regime, where global structure and semantic composition are primarily determined, with $t_{\min}=800$ performing best. A learning rate of $10^{-4}$ balances convergence speed and stability. Additional ablations are provided in Appendix~\ref{app:ablations}.

\section{Conclusion}
\label{sec:conclusion}
We presented \texttt{RankGPO}, a groupwise policy optimization  algorithm for aligning flow-matching video diffusion models with reward signals. Instead of adapting flow models to policy-gradient methods through ODE-to-SDE conversion, \texttt{RankGPO} casts alignment as within-group ranking and trains the model to match a reward-induced target ranking distribution using a ListNet-style cross-entropy objective. Across two backbones and four training objectives, \texttt{RankGPO} outperforms existing methods while requiring substantially less compute. By using group-level ranking, \texttt{RankGPO} provides a smooth, differentiable signal compatible with deterministic samplers, supports multi-reward alignment through advantage-level combination, and lowers the compute barrier for aligning large video models.
\section*{Acknowledgments}
This research is supported by the National Science Foundation under Grant No. 2543524. We also thank fal.ai for generously providing computational resources to support this research.

{
    \small
    \bibliographystyle{ieeenat_fullname}
    \bibliography{main}

@article{wang2024vidprom,
  title={{VidProM}: A million-scale real prompt-gallery dataset for text-to-video diffusion models},
  author={Wang, Wenhao and Yang, Yi},
  journal={Advances in Neural Information Processing Systems},
  volume={37},
  pages={65618--65642},
  year={2024}
}

@article{kong2024hunyuanvideo,
  title={	{HunyuanVideo}: A systematic framework for large video generative models},
  author={Kong, Weijie and Tian, Qi and Zhang, Zijian and Min, Rox and Dai, Zuozhuo and Zhou, Jin and Xiong, Jiangfeng and Li, Xin and Wu, Bo and Zhang, Jianwei and others},
  journal={arXiv preprint arXiv:2412.03603},
  year={2024}
}

@article{zheng2025vbench,
  title={{VBench-2.0}: Advancing video generation benchmark suite for intrinsic faithfulness},
  author={Zheng, Dian and Huang, Ziqi and Liu, Hongbo and Zou, Kai and He, Yinan and Zhang, Fan and Gu, Lulu and Zhang, Yuanhan and He, Jingwen and Zheng, Wei-Shi and others},
  journal={arXiv preprint arXiv:2503.21755},
  year={2025}
}

@article{li2025mixgrpo,
  title={{MixGRPO}: Unlocking flow-based {GRPO} efficiency with mixed {ODE-SDE}},
  author={Li, Junzhe and Cui, Yutao and Huang, Tao and Ma, Yinping and Fan, Chun and Cheng, Yiming and Yang, Miles and Zhong, Zhao and Bo, Liefeng},
  journal={arXiv preprint arXiv:2507.21802},
  year={2025}
}

@article{liu2025flow,
  title={{Flow-GRPO}: Training flow matching models via online {RL}},
  author={Liu, Jie and Liu, Gongye and Liang, Jiajun and Li, Yangguang and Liu, Jiaheng and Wang, Xintao and Wan, Pengfei and Zhang, Di and Ouyang, Wanli},
  journal={arXiv preprint arXiv:2505.05470},
  year={2025}
}

@inproceedings{radford2021learning,
  title={Learning transferable visual models from natural language supervision},
  author={Radford, Alec and Kim, Jong Wook and Hallacy, Chris and Ramesh, Aditya and Goh, Gabriel and Agarwal, Sandhini and Sastry, Girish and Askell, Amanda and Mishkin, Pamela and Clark, Jack and others},
  booktitle={International conference on machine learning},
  pages={8748--8763},
  year={2021},
  organization={PmLR}
}

@article{liu2025improving,
  title={Improving video generation with human feedback},
  author={Liu, Jie and Liu, Gongye and Liang, Jiajun and Yuan, Ziyang and Liu, Xiaokun and Zheng, Mingwu and Wu, Xiele and Wang, Qiulin and Xia, Menghan and Wang, Xintao and others},
  journal={arXiv preprint arXiv:2501.13918},
  year={2025}
}

@article{li2025branchgrpo,
  title={{BranchGRPO}: Stable and efficient {GRPO} with structured branching in diffusion models},
  author={Li, Yuming and Wang, Yikai and Zhu, Yuying and Zhao, Zhongyu and Lu, Ming and She, Qi and Zhang, Shanghang},
  journal={arXiv preprint arXiv:2509.06040},
  year={2025}
}

@article{wang2026tagrpo,
  title={{TAGRPO}: Boosting {GRPO} on Image-to-Video Generation with Direct Trajectory Alignment},
  author={Wang, Jin and Lu, Jianxiang and Xu, Guangzheng and Chen, Comi and Yang, Haoyu and Wang, Linqing and Chen, Peng and Chen, Mingtao and Hu, Zhichao and Wu, Longhuang and others},
  journal={arXiv preprint arXiv:2601.05729},
  year={2026}
}

@article{chen2025sana,
  title={{SANA-Video}: Efficient video generation with block linear diffusion transformer},
  author={Chen, Junsong and Zhao, Yuyang and Yu, Jincheng and Chu, Ruihang and Chen, Junyu and Yang, Shuai and Wang, Xianbang and Pan, Yicheng and Zhou, Daquan and Ling, Huan and others},
  journal={arXiv preprint arXiv:2509.24695},
  year={2025}
}

@article{infonca,
  title={Noise contrastive alignment of language models with explicit rewards},
  author={Chen, Huayu and He, Guande and Yuan, Lifan and Cui, Ganqu and Su, Hang and Zhu, Jun},
  journal={Advances in neural information processing systems},
  volume={37},
  pages={117784--117812},
  year={2024}
}

@article{sdpo,
  title={Discrete diffusion trajectory alignment via stepwise decomposition},
  author={Han, Jiaqi and Wang, Austin and Xu, Minkai and Chu, Wenda and Dang, Meihua and Ye, Haotian and Chen, Huayu and Yue, Yisong and Ermon, Stefano},
  journal={arXiv preprint arXiv:2507.04832},
  year={2025}
}

@article{schuhmann2022laion,
	title        = {Laion-5b: An open large-scale dataset for training next generation image-text models},
	author       = {Schuhmann, Christoph and Beaumont, Romain and Vencu, Richard and Gordon, Cade and Wightman, Ross and Cherti, Mehdi and Coombes, Theo and Katta, Aarush and Mullis, Clayton and Wortsman, Mitchell and others},
	year         = 2022,
	journal      = {arXiv preprint arXiv:2210.08402}
}

@article{hu2021lora,
	title        = {{LoRA}: Low-rank adaptation of large language models},
	author       = {Hu, Edward J and Shen, Yelong and Wallis, Phillip and Allen-Zhu, Zeyuan and Li, Yuanzhi and Wang, Shean and Wang, Lu and Chen, Weizhu},
	year         = 2021,
	journal      = {arXiv preprint arXiv:2106.09685}
}

@article{shao2024deepseekmath,
  title={{DeepSeekMath}: Pushing the limits of mathematical reasoning in open language models},
  author={Shao, Zhihong and Wang, Peiyi and Zhu, Qihao and Xu, Runxin and Song, Junxiao and Bi, Xiao and Zhang, Haowei and Zhang, Mingchuan and Li, YK and Wu, Yang and others},
  journal={arXiv preprint arXiv:2402.03300},
  year={2024}
}

@article{xue2025dancegrpo,
  title={{DanceGRPO}: Unleashing {GRPO} on Visual Generation},
  author={Xue, Zeyue and Wu, Jie and Gao, Yu and Kong, Fangyuan and Zhu, Lingting and Chen, Mengzhao and Liu, Zhiheng and Liu, Wei and Guo, Qiushan and Huang, Weilin and others},
  journal={arXiv preprint arXiv:2505.07818},
  year={2025}
}

@article{wan2025wan,
  title={Wan: Open and advanced large-scale video generative models},
  author={Wan, Team and Wang, Ang and Ai, Baole and Wen, Bin and Mao, Chaojie and Xie, Chen-Wei and Chen, Di and Yu, Feiwu and Zhao, Haiming and Yang, Jianxiao and others},
  journal={arXiv preprint arXiv:2503.20314},
  year={2025}
}

@article{wu2023human,
  title={Human preference score v2: A solid benchmark for evaluating human preferences of text-to-image synthesis},
  author={Wu, Xiaoshi and Hao, Yiming and Sun, Keqiang and Chen, Yixiong and Zhu, Feng and Zhao, Rui and Li, Hongsheng},
  journal={arXiv preprint arXiv:2306.09341},
  year={2023}
}

@article{luo2025reinforcing,
  title={Reinforcing Diffusion Models by Direct Group Preference Optimization},
  author={Luo, Yihong and Hu, Tianyang and Tang, Jing},
  journal={arXiv preprint arXiv:2510.08425},
  year={2025}
}

@article{he2025neighbor,
  title={Neighbor {GRPO}: Contrastive {ODE} Policy Optimization Aligns Flow Models},
  author={He, Dailan and Feng, Guanlin and Ge, Xingtong and Niu, Yazhe and Zhang, Yi and Ma, Bingqi and Song, Guanglu and Liu, Yu and Li, Hongsheng},
  journal={arXiv preprint arXiv:2511.16955},
  year={2025}
}

@inproceedings{esser2024scaling,
  title={Scaling rectified flow transformers for high-resolution image synthesis},
  author={Esser, Patrick and Kulal, Sumith and Blattmann, Andreas and Entezari, Rahim and M{\"u}ller, Jonas and Saini, Harry and Levi, Yam and Lorenz, Dominik and Sauer, Axel and Boesel, Frederic and others},
  booktitle={Forty-first international conference on machine learning},
  year={2024}
}

@article{guo2025deepseek,
  title={{DeepSeek-R1}: Incentivizing reasoning capability in {LLMs} via reinforcement learning},
  author={Guo, Daya and Yang, Dejian and Zhang, Haowei and Song, Junxiao and Wang, Peiyi and Zhu, Qihao and Xu, Runxin and Zhang, Ruoyu and Ma, Shirong and Bi, Xiao and others},
  journal={arXiv preprint arXiv:2501.12948},
  year={2025}
}

@inproceedings{cao2007learning,
  title={Learning to rank: from pairwise approach to listwise approach},
  author={Cao, Zhe and Qin, Tao and Liu, Tie-Yan and Tsai, Ming-Feng and Li, Hang},
  booktitle={Proceedings of the 24th international conference on Machine learning},
  pages={129--136},
  year={2007}
}

@article{liu2022flow,
  title={Flow straight and fast: Learning to generate and transfer data with rectified flow},
  author={Liu, Xingchao and Gong, Chengyue and Liu, Qiang},
  journal={arXiv preprint arXiv:2209.03003},
  year={2022}
}
}
\clearpage
\setcounter{dbltopnumber}{2}
\setcounter{section}{0}
\renewcommand{\thesection}{\Alph{section}}
\renewcommand{\theHsection}{suppl.\Alph{section}}
\setcounter{figure}{0}
\renewcommand{\thefigure}{S\arabic{figure}}
\renewcommand{\theHfigure}{suppl.\arabic{figure}}
\setcounter{table}{0}
\renewcommand{\thetable}{S\arabic{table}}
\renewcommand{\theHtable}{suppl.\arabic{table}}
\setcounter{equation}{0}
\renewcommand{\theequation}{S\arabic{equation}}
\renewcommand{\theHequation}{suppl.\arabic{equation}}

\twocolumn[{
  {\headfont\bfseries\LARGE Appendix\par\vspace{1.0em}}

  \noindent
  \begin{minipage}{\textwidth}
    \centering
    \includegraphics[width=0.9\textwidth]{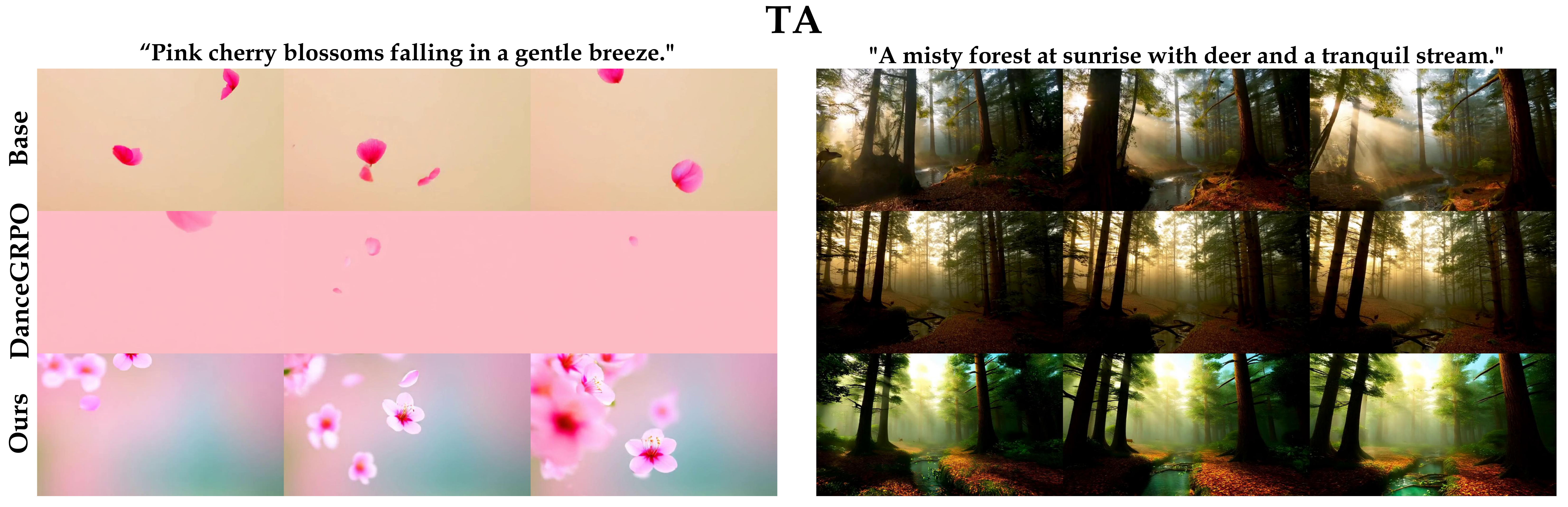}
    \captionsetup{hypcap=false}
    \captionof{figure}{Qualitative comparison on the TA objective.
    Frames from Wan2.1, DanceGRPO, and \texttt{RankGPO} under TA
    training. \texttt{RankGPO} produces stronger prompt adherence
    than both baselines, faithfully rendering the cherry blossoms
    in the first prompt and the deer and stream described in the
    second, where the base model and DanceGRPO omit or distort
    key elements.}
    \label{fig:qual_ta}
  \end{minipage}

  \vspace{1em}
}]

\startcontents[appendix]

\section*{Table of Contents}

\printcontents[appendix]{}{1}{\setcounter{tocdepth}{2}}

\vspace{1em}

\section{Additional Results}

We provide the full prompts and videos for all qualitative results in the paper, along with additional qualitative results across all reward configurations and SANA-Video, on our project website at \url{https://rankgpo.github.io}.

\begin{table*}[t]
    \centering
    \small
    \setlength{\tabcolsep}{8pt}
    \begin{tabular}{lccccc}
        \toprule
        Method & Human Fidelity & Physics & Commonsense
        & Controllability & Total \\
        \midrule
        DanceGRPO  & 81.8 & 64.1 & 70.0 & \textbf{28.3} & 61.0 \\
        BranchGRPO & 74.8 & 67.8 & 70.0 & 23.4 & 59.0 \\
        DGPO       & 78.1 & 61.0 & 65.0 & 23.4 & 56.9 \\
        Ours       & \textbf{93.7} & \textbf{84.9} & \textbf{75.0}
                   & 26.9 & \textbf{70.1} \\
        \bottomrule
    \end{tabular}
    \caption{Comparison with additional alignment baselines.
    VBench-2.0 results for methods trained under the VQ+MQ+TA
    objective with identical GPU-hour budgets.
    Best results in each column are in bold.}
    \label{tab:additional_baselines}
\end{table*}

\section{Additional Baseline Comparisons}
\label{app:baselines}

We additionally compare RankGPO against BranchGRPO
\cite{li2025branchgrpo} and DGPO \cite{luo2025reinforcing},
which we adapt to video generation. All methods are
trained on Wan2.1 using the VQ+MQ+TA reward configuration
under an identical compute budget of 60 GPU-hours
using NVIDIA L40 GPUs. We evaluate all methods on the
same VBench-2.0 prompt set used in the main paper.
As shown in Table~\ref{tab:additional_baselines},
RankGPO achieves the highest overall score, with
particularly strong improvements in human fidelity and
physics, demonstrating its effectiveness against both
efficiency-focused GRPO and deterministic preference
optimization methods.

\begin{table*}[t]
\centering
\small
\begin{tabular}{l|ccccc}
\toprule
 & \multicolumn{5}{c}{TA} \\
Method 
& HPS & VQ & MQ & TA & CLIP-T \\
\midrule
Wan2.1
& 0.223 $\pm$ 0.035 & 2.299 $\pm$ 1.075 & 0.541 $\pm$ 0.885 & 4.683 $\pm$ 2.554 & 0.688 $\pm$ 0.027 \\

DanceGRPO
& 0.222 $\pm$ 0.037 & 2.408 $\pm$ 1.075 & 0.670 $\pm$ 0.906 & 4.632 $\pm$ 2.659 & 0.689 $\pm$ 0.026 \\

Ours
& \textbf{0.245 $\pm$ 0.031} & \textbf{3.040 $\pm$ 1.334} & \textbf{0.848 $\pm$ 0.979} & \textbf{5.327 $\pm$ 2.476} & \textbf{0.694 $\pm$ 0.026} \\
\bottomrule
\end{tabular}
\caption{Results on the TA objective. \texttt{RankGPO} outperforms DanceGRPO on the in-domain TA reward and improves out-of-domain HPS, VQ, MQ, and CLIP-T over both the base model and DanceGRPO. Best results in each column are in bold.}
\label{tab:ta}
\end{table*}

\section{TA Reward}
\label{app:ta}

We report the single-head TA training results separately here. Table~\ref{tab:ta} shows that \texttt{RankGPO} improves the in-domain TA reward from $4.683 \to 5.327$, outperforming both Wan2.1 and DanceGRPO. Out-of-domain metrics also improve over both baselines, with HPS rising from $0.223 \to 0.245$, VQ from $2.299 \to 3.040$, MQ from $0.541 \to 0.848$, and CLIP-T from $0.688 \to 0.694$. This indicates that optimizing for TA under RankGPO strengthens prompt adherence without sacrificing other quality dimensions. Figure~\ref{fig:qual_ta} shows qualitative examples: RankGPO faithfully renders the cherry blossoms and the deer and stream described in the prompts, where the base model and DanceGRPO omit or distort key elements.

\begin{algorithm*}[!t]
\caption{RankGPO Algorithm}
\label{alg:RankGPO}
\centering
\begin{minipage}{\textwidth}
\begin{algorithmic}[1]

\REQUIRE Policy $\pi_\theta$, reference policy $\pi_{\theta_{\mathrm{ref}}}$,
reward heads $\{R_m\}_{m=1}^M$, prompt dataset $\mathcal{D}$,
group size $k$, learning rate $\eta$, iterations $N$
\ENSURE Optimized policy $\pi_\theta$

\FOR{$n = 1$ to $N$}
    \STATE Sample prompt batch $\mathcal{B} \sim \mathcal{D}$

    \FOR{each prompt $x \in \mathcal{B}$}
        \STATE Generate $\{v_i\}_{i=1}^k
        \sim \pi_\theta(\cdot \mid x)$ with the deterministic sampler

        \STATE Compute rewards $\{r_i^{(m)}\}_{i=1}^k$
        using each reward head $R_m$

        \STATE Compute group-normalized advantages
        $\{a_i\}_{i=1}^k$

        \STATE Construct target ranking distribution
        $q \leftarrow \mathrm{softmax}(a/\tau_q)$

        \STATE Sample a group-shared flow timestep $t$ and noise
        $\epsilon$; construct $(\tilde z_i,t,u_i)$ for each $v_i$

        \STATE Predict velocities
        $\hat u_i^\theta \leftarrow \pi_\theta(\tilde z_i,t,x)$
        and
        $\hat u_i^{\mathrm{ref}}
        \leftarrow \pi_{\theta_{\mathrm{ref}}}(\tilde z_i,t,x)$

        \STATE Compute flow errors
        $\ell_i^\theta$ and $\ell_i^{\mathrm{ref}}$

        \STATE Construct model ranking distribution
        $p \leftarrow \mathrm{softmax}(-\ell^\theta/\tau_p)$
    \ENDFOR

    \STATE Compute $\mathcal{L}_{\mathrm{RankGPO}}$ over all prompt groups
    in $\mathcal{B}$ by Eq.~\eqref{eq:final_loss}

    \STATE Update
    $\theta \leftarrow
    \theta-\eta\nabla_\theta \mathcal{L}_{\mathrm{RankGPO}}$

    \STATE Update $\theta_{\mathrm{ref}}$ by EMA
\ENDFOR

\end{algorithmic}
\end{minipage}%
\end{algorithm*}

\section{Algorithm}
The full optimization procedure of \texttt{RankGPO} is described in Algorithm~\ref{alg:RankGPO}.

\begin{table*}[t]
\centering
\small
\begin{tabular}{lcccc}
\toprule
Method & HPS & VQ & MQ & CLIP-T \\
\midrule
\multicolumn{5}{l}{\underline{\textit{HPS+CLIP}}} \\
Wan2.1
& 0.223 $\pm$ 0.035
& 2.299 $\pm$ 1.075
& 0.541 $\pm$ 0.885
& 0.688 $\pm$ 0.027 \\
DanceGRPO
& 0.249 $\pm$ 0.033
& \textbf{2.839 $\pm$ 1.268}
& 0.712 $\pm$ 0.853
& 0.691 $\pm$ 0.026 \\
Ours
& \textbf{0.271 $\pm$ 0.025}
& 2.756 $\pm$ 1.344
& \textbf{0.791 $\pm$ 1.076}
& \textbf{0.696 $\pm$ 0.024} \\
\midrule
\multicolumn{5}{l}{\underline{\textit{VQ}}} \\
Wan2.1
& 0.223 $\pm$ 0.035
& 2.299 $\pm$ 1.075
& 0.541 $\pm$ 0.885
& 0.688 $\pm$ 0.027 \\
DanceGRPO
& 0.219 $\pm$ 0.036
& 2.916 $\pm$ 1.182
& 0.812 $\pm$ 0.956
& 0.690 $\pm$ 0.026 \\
Ours
& \textbf{0.237 $\pm$ 0.034}
& \textbf{3.424 $\pm$ 1.368}
& \textbf{1.137 $\pm$ 1.084}
& \textbf{0.692 $\pm$ 0.026} \\
\midrule
\multicolumn{5}{l}{\underline{\textit{MQ}}} \\
Wan2.1
& 0.223 $\pm$ 0.035
& 2.299 $\pm$ 1.075
& 0.541 $\pm$ 0.885
& 0.688 $\pm$ 0.027 \\
DanceGRPO
& 0.226 $\pm$ 0.033
& 2.633 $\pm$ 1.256
& 0.838 $\pm$ 1.034
& 0.688 $\pm$ 0.028 \\
Ours
& \textbf{0.231 $\pm$ 0.039}
& \textbf{2.960 $\pm$ 1.350}
& \textbf{1.433 $\pm$ 1.178}
& 0.688 $\pm$ 0.027 \\
\bottomrule
\end{tabular}
\caption{Main results across HPS+CLIP, VQ, and MQ
with standard deviations. Same setup as the main paper,
with per-metric standard deviations included.}
\label{tab:main_results_std}
\end{table*}

\begin{table*}[t]
\centering
\small
\begin{tabular}{l|ccccc}
\toprule
 & \multicolumn{5}{c}{VQ+MQ+TA} \\
Method 
& HPS & VQ & MQ & TA & CLIP-T \\
\midrule
Wan2.1
& 0.223 $\pm$ 0.035 & 2.299 $\pm$ 1.075 & 0.541 $\pm$ 0.885 & 4.683 $\pm$ 2.554 & 0.688 $\pm$ 0.027 \\

DanceGRPO
& 0.232 $\pm$ 0.036 & 2.956 $\pm$ 1.287 & 0.896 $\pm$ 0.977 & 4.789 $\pm$ 2.641 & 0.692 $\pm$ 0.027 \\

Ours
& \textbf{0.243 $\pm$ 0.034} & \textbf{3.304 $\pm$ 1.364} & \textbf{1.174 $\pm$ 1.180} & \textbf{4.984 $\pm$ 2.510} & \textbf{0.693 $\pm$ 0.026} \\
\bottomrule
\end{tabular}
\caption{Main results on the combined VQ+MQ+TA objective with standard deviations. Same setup as Table~\ref{tab:vqmqta}, with per-metric standard deviations.}
\label{tab:vqmqta_std}
\end{table*} 

\section{Additional Ablations}
\label{app:ablations}

We provide additional ablations that complement the main paper, studying the effect of the classifier-free guidance schedule, the number of denoising steps used during group sampling, training length, and the regularization coefficients $\lambda_{\mathrm{prox}}$ and $\lambda_{\mathrm{drift}}$. Unless otherwise specified, all ablations are conducted
on Wan2.1 for 100 training steps. Tables~\ref{tab:main_results_std} and~\ref{tab:vqmqta_std} report the corresponding main results
with per-metric standard deviations.

\begin{table}[!htbp]
\centering
\small
\begin{tabular}{c|cccc}
\toprule
CFG Steps 
& HPS & VQ & MQ & CLIP-T \\
\midrule
Wan2.1
& 0.223 & 2.299 & 0.541 & 0.688 \\

0
& 0.259 & 2.815 & 0.963 & 0.695 \\

3
& \textbf{0.266} & \textbf{3.042} & 0.849 & \textbf{0.698} \\

10
& 0.259 & 2.751 & 0.662 & 0.696 \\
\bottomrule
\end{tabular}
\caption{CFG steps ablation. Disabling CFG yields lower quality than the 3-step setting, while applying CFG across all denoising steps slows training and weakens reward gains. Restricting CFG to the first 3 steps gives the best
overall performance while also lowering rollout cost.}
\label{tab:cfg_ablation}
\end{table}

\subsection{Ablation on Classifier-Free Guidance Steps}

Table~\ref{tab:cfg_ablation} ablates the number of denoising steps for which classifier-free guidance (CFG) is applied during training rollouts in the HPS+CLIP setting. All RankGPO variants substantially improve over the Wan2.1 baseline, confirming robustness to the CFG schedule. Disabling CFG entirely yields lower overall quality than the 3-step setting, while applying CFG across all 10 denoising steps slows training and weakens reward gains. Restricting CFG to the first 3 denoising steps achieves the strongest overall performance while also reducing rollout cost relative to full-trajectory CFG, and we adopt this setting as our default.

\begin{table}[!htbp]
\centering
\small
\begin{tabular}{c|cccc}
\toprule
Steps 
& HPS & VQ & MQ & CLIP-T \\
\midrule
Wan2.1
& 0.223 & 2.299 & 0.541 & 0.688 \\

5
& 0.258 & 2.800 & 0.903 & 0.693 \\

10
& \textbf{0.259} & \textbf{2.815} & \textbf{0.963} & \textbf{0.695} \\

20
& 0.257 & 2.807 & 0.878 & 0.692 \\
\bottomrule
\end{tabular}
\caption{Inference steps ablation. \texttt{RankGPO} is robust across inference step counts, with all settings substantially improving over the Wan2.1 baseline and differences across 5, 10, and 20 steps remaining small. We adopt 10 steps as a balance between sampling speed and performance.}
\label{tab:inference_steps}
\end{table}

\begin{table}[!htbp]
\centering
\small
\begin{tabular}{c|cccc}
\toprule
Steps 
& HPS & VQ & MQ & CLIP-T \\
\midrule
0
& 0.223 & 2.299 & 0.541 & 0.688 \\

50
& 0.227 & 2.633 & 0.782 & 0.688 \\

150
& 0.237 & 3.424 & 1.137 & \textbf{0.692} \\

250
& \textbf{0.237} & \textbf{3.792} & \textbf{1.402} & 0.687 \\
\bottomrule
\end{tabular}
\caption{Step ablation. In-domain VQ rises monotonically with training, while out-of-domain CLIP-T peaks at 150 steps and degrades beyond. We adopt 150 steps as our default to balance in-domain reward gains against out-of-domain fidelity.}
\label{tab:steps_ablation}
\end{table}

\begin{table}[!htbp]
\centering
\small
\setlength{\tabcolsep}{4.5pt}
\begin{tabular}{l|ccccc}
\toprule
Coefficient 
& HPS & VQ & MQ & CLIP-T \\
\midrule
Wan2.1
& 0.223 & 2.299 & 0.541 & 0.688 \\

$\lambda_{\mathrm{prox}}=0,\ \lambda_{\mathrm{drift}}=0$
& 0.090 & 2.668 & 0.730 & 0.589 \\

$\lambda_{\mathrm{prox}}=0.05,\ \lambda_{\mathrm{drift}}=0$
& 0.236 & 3.094 & 0.729 & 0.693 \\

$\lambda_{\mathrm{prox}}=0.1,\ \lambda_{\mathrm{drift}}=0$
& 0.235 & 2.813 & 0.603 & \textbf{0.694} \\

$\lambda_{\mathrm{prox}}=0,\ \lambda_{\mathrm{drift}}=0.3$
& 0.234 & \textbf{3.243} & \textbf{1.135} & 0.692 \\

$\lambda_{\mathrm{prox}}=0,\ \lambda_{\mathrm{drift}}=1.0$
& 0.215 & 2.840 & 1.025 & 0.682 \\

$\lambda_{\mathrm{prox}}=0.05,\ \lambda_{\mathrm{drift}}=0.3$
& \textbf{0.236} & \underline{3.217} & \underline{1.085} & \textbf{0.694} \\
\bottomrule
\end{tabular}
\caption{Regularization ablation. Without regularization, the ranking objective can satisfy the within-group ordering by degrading absolute generation quality. The proximity term anchors the policy near the reference and the drift penalty discourages degradation in mean flow-matching error, but overly large values of either reduce reward gains. $\lambda_{\mathrm{prox}}$ = 0.05 and $\lambda_{\mathrm{drift}}$ = 0.3 give the best balance across metrics.}
\label{tab:reg_ablation_full}
\end{table}

\subsection{Ablation on Inference Steps}
Table~\ref{tab:inference_steps} ablates the number of denoising steps used by the deterministic ODE sampler during group sampling in the HPS+CLIP setting. \texttt{RankGPO} is robust across step counts, with 5, 10, and 20 steps all substantially improving over the Wan2.1 baseline and differing only marginally from one another. We adopt 10 steps as our default, which gives the strongest results across metrics while keeping group sampling cost low.

\subsection{Ablation on Training Steps}
\label{app:training_steps}
Table~\ref{tab:steps_ablation} ablates the number of training steps in the VQ setting. In-domain VQ improves monotonically throughout training, while out-of-domain CLIP-T improves up to 150 steps but begins to degrade beyond this point. This reflects the expected reward–fidelity tradeoff under prolonged reward optimization. We adopt 150 steps as our default, which captures most of the in-domain reward gains while preserving out-of-domain quality.

\subsection{Ablation on Regularization Lambda (\texorpdfstring{$\lambda$}{lambda})}

Table~\ref{tab:reg_ablation_full} sweeps the regularization coefficients ($\lambda_{\mathrm{prox}}$ and $\lambda_{\mathrm{drift}}$) in the VQ setting. Without regularization, the ranking objective can satisfy the within-group ordering by degrading absolute generation quality, particularly under more challenging reward configurations such as VideoAlign. Adding $\lambda_{\mathrm{prox}}$ alone anchors the policy near the reference and restores fidelity, while adding $\lambda_{\mathrm{drift}}$ alone yields stronger quality gains. Increasing either coefficient beyond its optimal value reduces reward gains: $\lambda_{\mathrm{prox}}=0.1$ over-constrains the policy, and $\lambda_{\mathrm{drift}}=1.0$ dampens optimization pressure. The combination of $\lambda_{\mathrm{prox}}=0.05$, $\lambda_{\mathrm{drift}}=0.3$ gives the best overall balance across metrics, and we adopt these values as our default.

\begin{figure*}[!t]
  \centering

  \begin{subfigure}[t]{0.36\textwidth}
    \vspace{0pt}
    \centering
    \includegraphics[width=\linewidth]{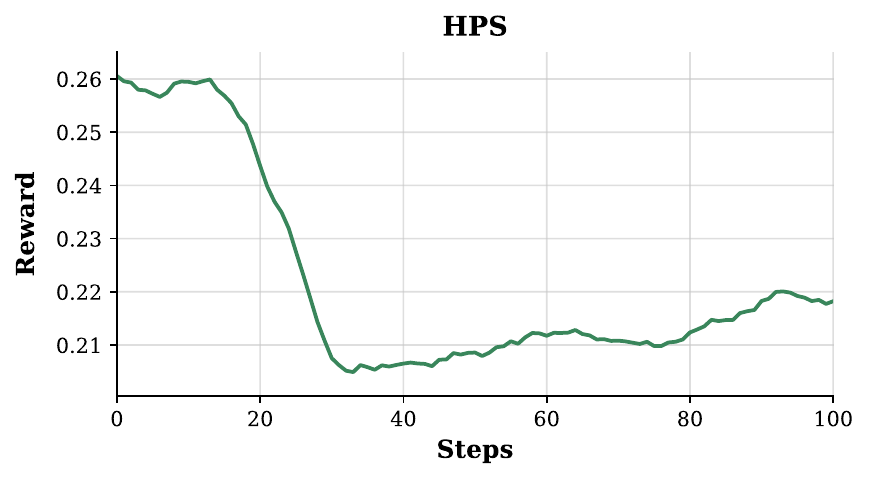}
    \caption{HPS}
  \end{subfigure}
  \hspace{0.03\textwidth}
  \begin{subfigure}[t]{0.36\textwidth}
    \vspace{0pt}
    \centering
    \includegraphics[width=\linewidth]{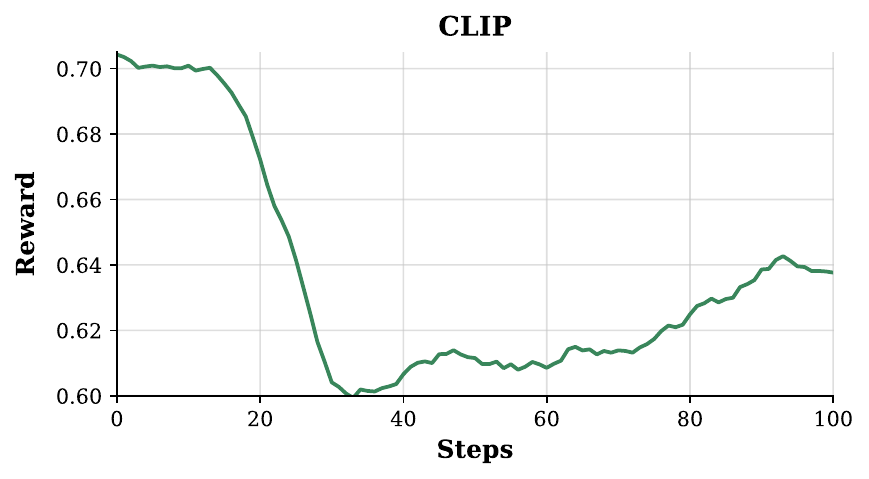}
    \caption{CLIP-T}
  \end{subfigure}

  \caption{Training with advantage-weighted regression.
  Replacing the listwise ranking objective with flow-matching
  regression weighted by the softmax-normalized reward
  advantages ($q_i$ in Eq.~\ref{eq:target_dist}) leads to
  training collapse across both reward metrics. Curves are
  smoothed with a moving average for visualization.}
  \label{fig:awr}

  \medskip

  \begin{subfigure}[t]{0.36\textwidth}
    \vspace{0pt}
    \centering
    \includegraphics[width=\linewidth]{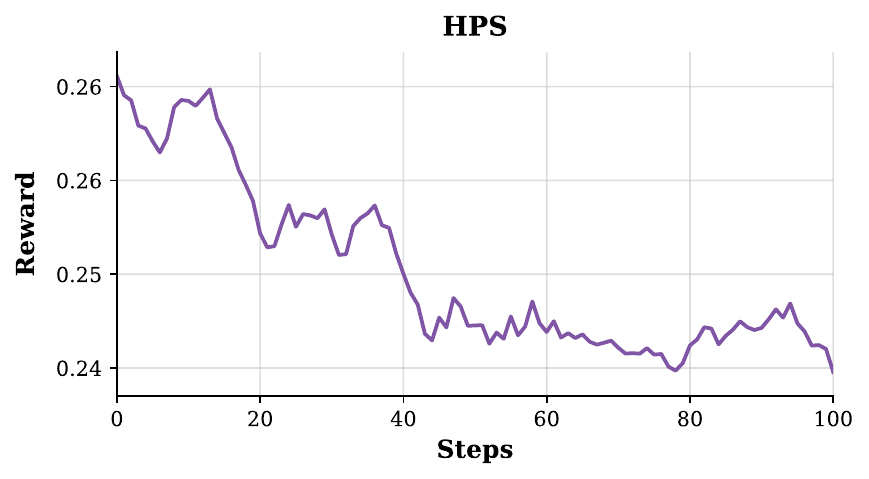}
    \caption{HPS}
  \end{subfigure}
  \hspace{0.03\textwidth}
  \begin{subfigure}[t]{0.36\textwidth}
    \vspace{0pt}
    \centering
    \includegraphics[width=\linewidth]{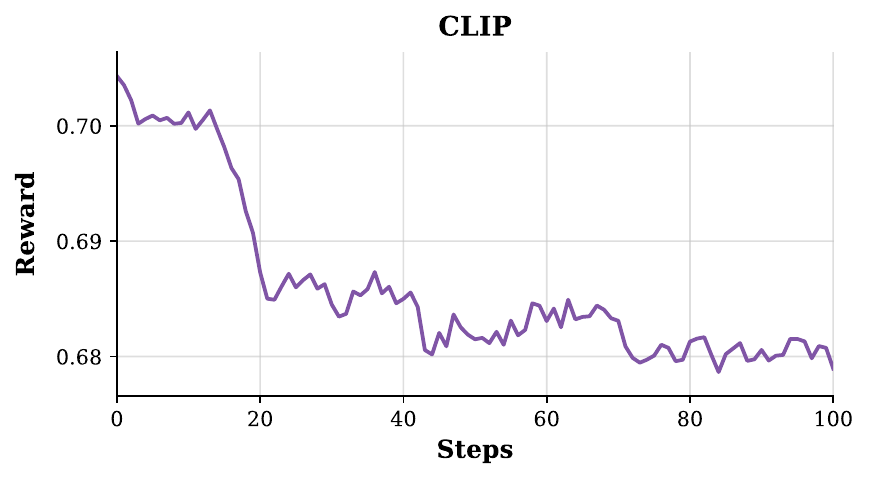}
    \caption{CLIP-T}
  \end{subfigure}

  \caption{Training with regularization only.
  Removing the ranking objective and retaining only the
  regularization terms fails to improve either reward metric.
  Curves are smoothed with a moving average for visualization.}
  \label{fig:regonly}
\end{figure*}

\subsection{Advantage-Weighted Regression}

To investigate the importance of explicit ranking alignment, 
we replace the listwise ranking objective with advantage-weighted 
flow-matching regression, using the same reward-induced 
distribution $q_i$ (Eq.~\ref{eq:target_dist}) to weight the individual flow-matching 
errors. As shown in Figure~\ref{fig:awr}, this formulation 
leads to training collapse under the HPS+CLIP objective. 
These results highlight the importance of explicitly modeling 
relative preferences through ranking rather than directly 
weighting the flow-matching errors by reward-derived advantages.

\begin{table}[!t]
    \centering
    \small
    \begin{tabular}{lcc}
        \toprule
        Method & Rollout (s) & Optimization (s) \\
        \midrule
        DanceGRPO & 197.27 & 225.15 \\
        Ours      & 202.12 & \textbf{133.03} \\
        \bottomrule
    \end{tabular}
    \caption{Computational efficiency breakdown.
    Average rollout and optimization times per training
    step under the VQ+MQ+TA objective.}
    \label{tab:compute_breakdown}
\end{table}

\subsection{Regularization Only}

To isolate the contribution of the ranking objective from 
the regularization terms, we remove $\mathcal{L}_{\mathrm{rank}}$ 
and train using only the velocity-space proximity and 
loss-drift penalties. As shown in Figure~\ref{fig:regonly}, 
regularization alone fails to produce reward improvements 
under the HPS+CLIP objective. This demonstrates that the 
regularizers alone are insufficient for reward alignment 
and highlights the importance of the ranking objective 
in driving reward improvements.

\subsection{Computational Efficiency Breakdown}
\label{app:compute_breakdown}
To better understand the computational savings of RankGPO,
we measure the average rollout and optimization times per
training step for RankGPO and DanceGRPO under the VQ+MQ+TA
objective using four NVIDIA L40 GPUs. As shown in
Table~\ref{tab:compute_breakdown}, while both methods exhibit
comparable rollout times, RankGPO reduces optimization time
by approximately $1.7\times$. The overall reduction in
training compute therefore stems from both more efficient
optimization and faster convergence, requiring
fewer training steps.

\begin{table}[t]
    \centering
    \small
    \begin{tabular}{cc}
        \toprule
        Group Size ($k$) & GPU-Hours \\
        \midrule
        2  & 0.32 \\
        6  & 0.65 \\
        12 & 1.18 \\
        24 & 2.17 \\
        \bottomrule
    \end{tabular}
    \caption{Computational cost across group sizes.
    Training cost for 100 steps under the HPS+CLIP objective, reported as L40S GPU-Hours.}
    \label{tab:group_compute}
\end{table}

\subsection{Group Size and Computational Cost}

While increasing the group size improves reward alignment
(Figure~\ref{fig:ablation}), it also increases
training cost. Table~\ref{tab:group_compute} reports the
computational cost across different group sizes for 100
training steps under the HPS+CLIP objective using NVIDIA
L40S GPUs. Training cost scales approximately linearly
with group size, while reward improvements exhibit
diminishing returns, motivating our choice of $k=12$
as a balance between alignment performance and
computational efficiency.

\begin{table}[!t]
    \centering
    \small
    \setlength{\tabcolsep}{4pt}
    \begin{tabular}{lcccc}
        \toprule
        Method & HPS $\uparrow$ & Aesthetic $\uparrow$ & CLIP-T $\uparrow$ 
        & GPU-Hours $\downarrow$ \\
        \midrule
        Baseline  & 0.286 & 6.623 & 0.729 & -- \\
        Flow-GRPO & 0.291 & 6.747 & \textbf{0.734} & 92 \\
        Ours      & \textbf{0.296} & \textbf{7.019} & 0.729 & \textbf{4} \\
        \bottomrule
    \end{tabular}
    \caption{Image-generation results on Stable Diffusion 3.5 Medium.
    Our method achieves the highest HPS and LAION Aesthetic scores while
    requiring substantially fewer GPU-hours than Flow-GRPO, with comparable
    text alignment.}
    \label{tab:image_generation_results}
\end{table}

\begin{figure*}[!ht]
  \centering

  \begin{subfigure}[t]{0.32\textwidth}
    \vspace{0pt}
    \centering
    \includegraphics[width=\linewidth]{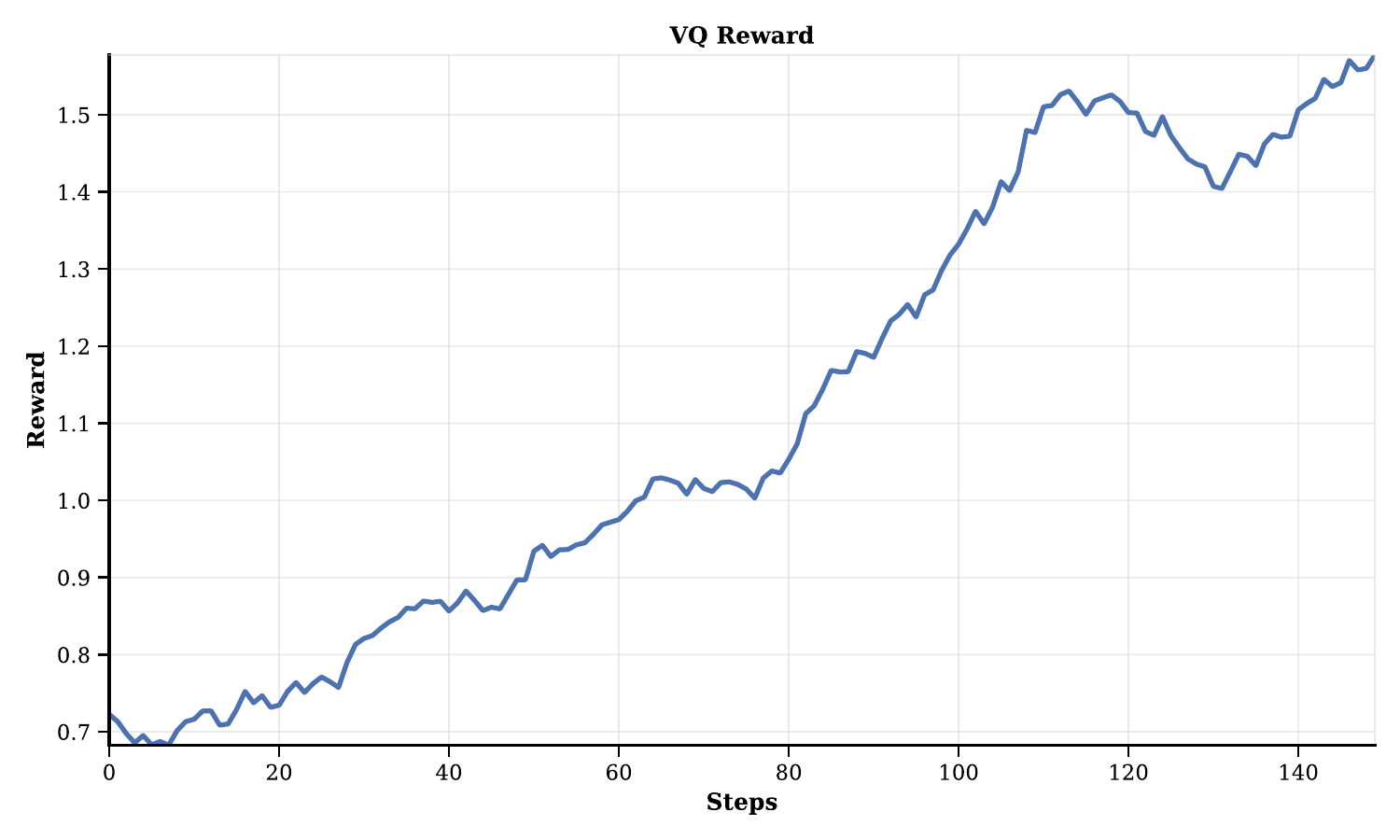}
    \caption{Visual Quality}
  \end{subfigure}
  \hfill
  \begin{subfigure}[t]{0.32\textwidth}
    \vspace{0pt}
    \centering
    \includegraphics[width=\linewidth]{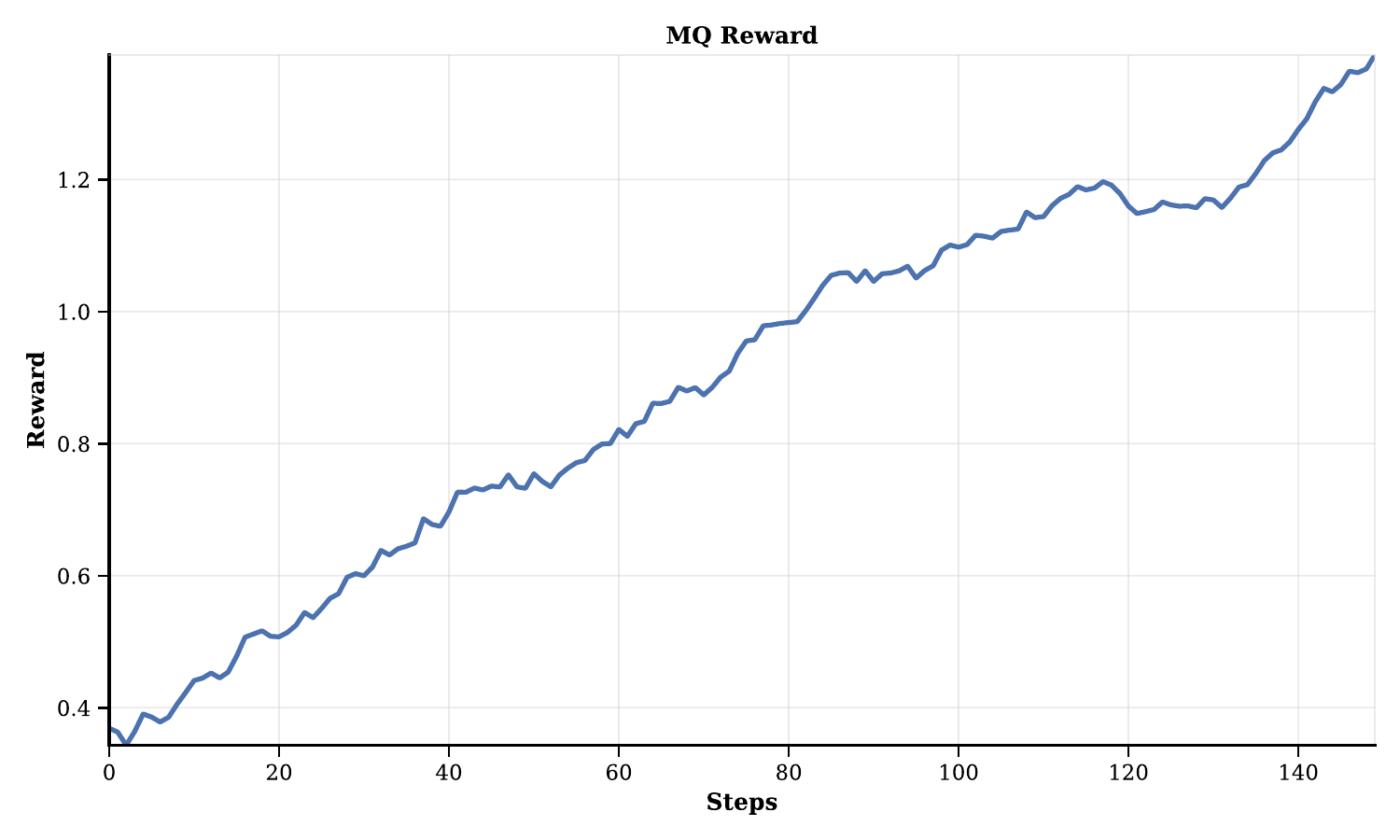}
    \caption{Motion Quality}
  \end{subfigure}
  \hfill
  \begin{subfigure}[t]{0.32\textwidth}
    \vspace{0pt}
    \centering
    \includegraphics[width=\linewidth]{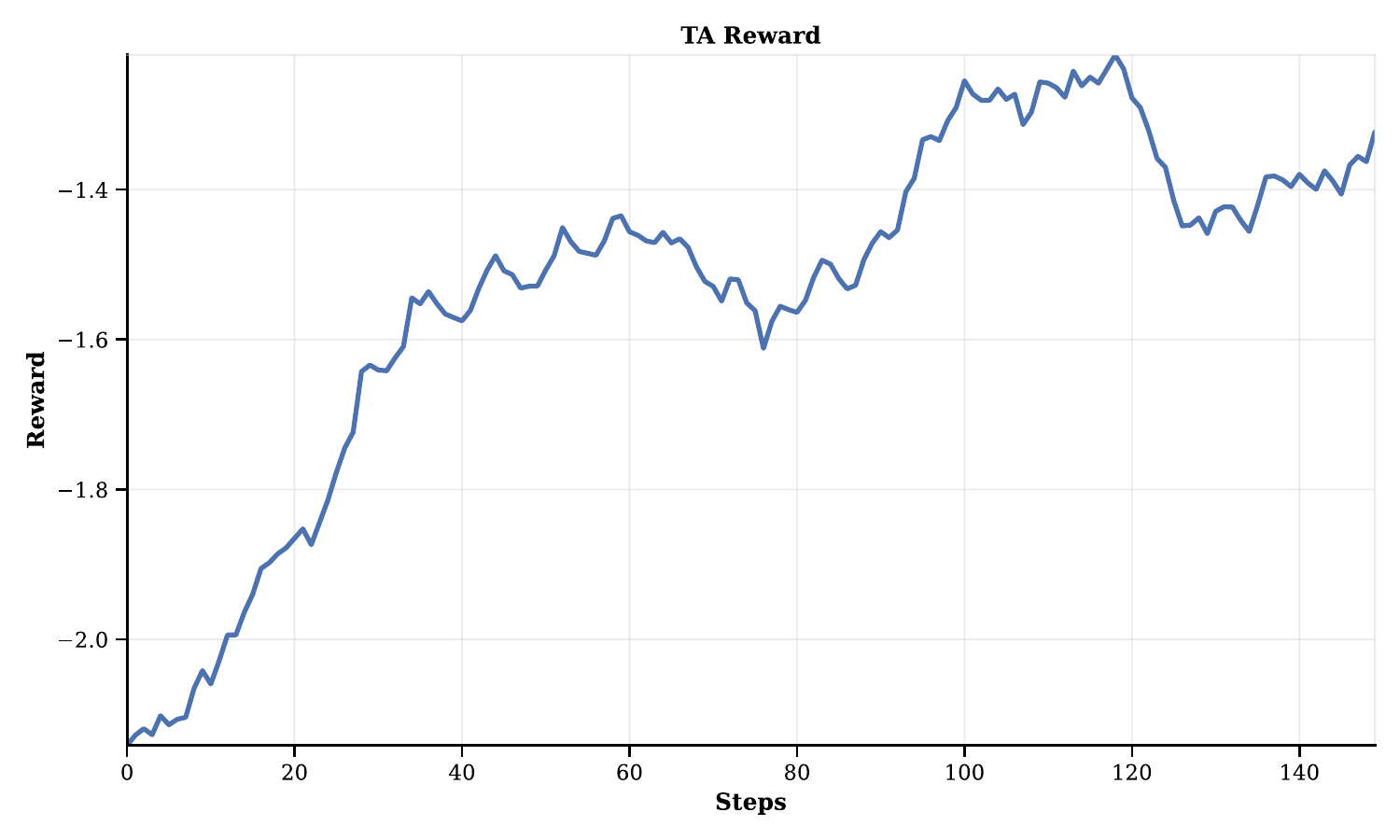}
    \caption{Text Alignment}
  \end{subfigure}

  \caption{Reward dynamics on Wan2.1.
  In-domain reward over training for (a) VQ, (b) MQ,
  and (c) TA. Curves are smoothed with a moving average
  for visualization. \texttt{RankGPO} exhibits consistent
  reward improvement throughout training across all
  three objectives.}
  \label{fig:reward}
\end{figure*}

\subsection{Extension to Image Generation}

Although our primary experiments focus on video generation, we additionally evaluate whether our method transfers to text-to-image flow models. In Table~\ref{tab:image_generation_results}, we fine-tune \texttt{stabilityai/stable-diffusion-3.5-medium} \cite{esser2024scaling} using HPS as the sole reward and compare against the pretrained model and Flow-GRPO \cite{liu2025flow}. Apart from backbone-specific settings, we retain the hyperparameters of our main HPS configuration, using $512\times512\times1$ training samples and a guidance scale of $4.5$ to match the Stable Diffusion setup. Both alignment methods are trained using four NVIDIA L40 GPUs. Our method is trained for only 4 GPU-hours, compared with 92 GPU-hours for Flow-GRPO. We evaluate 200 generated images per method using HPS, LAION Aesthetic \cite{schuhmann2022laion}, and CLIP-T. Our method achieves the highest HPS and Aesthetic scores, while maintaining comparable text alignment. Since Aesthetic is not optimized during training, its improvement suggests that the HPS gains reflect broader improvements in visual quality rather than solely overfitting to the training reward. Overall, our method transfers effectively to image generation while requiring approximately $23\times$ less training compute than Flow-GRPO.

\section{Limitations and Broader Impact}

 Like all reward-driven alignment methods, \texttt{RankGPO} inherits the biases of the given reward models. Reward hacking on a single axis is partially constrained by the proximity and drift regularizers, but as Table~\ref{tab:steps_ablation} shows, prolonged training eventually produces a tradeoff between in-domain reward and out-of-domain fidelity. Determining the right stopping point still requires monitoring out-of-domain metrics during training. For broader impacts, \texttt{RankGPO} is a reward-alignment method, and as with other RL-based alignment techniques, careful curation of reward signals and downstream evaluation are necessary before deployment.

\section{User Study}
\label{app:user_study}
\begin{figure*}[!p]
    \centering
    \includegraphics[width=0.7\textwidth]{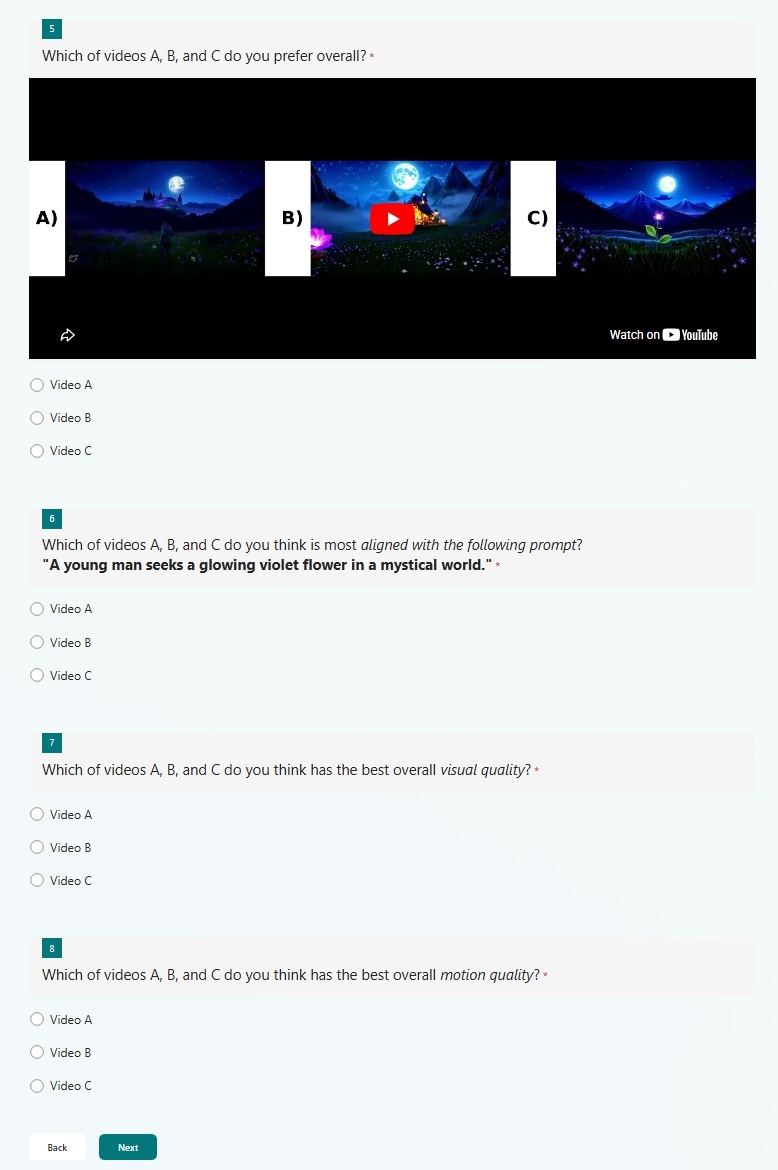}
    \caption{Example page from the user study. Participants viewed side-by-side videos labeled A, B, and C in randomized method order, then selected the best video for overall preference, prompt alignment, visual quality, and motion quality.}
    \label{fig:user_study_appendix}
\end{figure*}

We conducted a user study on Prolific with 30 participants comparing videos generated by Wan2.1, DanceGRPO, and \texttt{RankGPO}. The study consisted of 30 videos, arranged in three-way side-by-side comparisons labeled A, B, and C, with the method order randomized. For each comparison, participants selected the best video according to overall preference, prompt alignment, visual quality, and motion quality. An example of the study interface and the full questions shown to participants are provided in Figure~\ref{fig:user_study_appendix}. 

Win rates were computed as the fraction of votes assigned to each method for each question type. As shown in Table~\ref{tab:user study}, \texttt{RankGPO} achieves the highest win rate across all categories, indicating that its outputs are consistently preferred by human evaluators.

\section{Reward Optimization Dynamics}
Figure~\ref{fig:reward} plots the in-domain reward over training for the VQ, MQ, and TA objectives. For visualization, curves are smoothed with a moving average. Across all three objectives, \texttt{RankGPO} exhibits consistent reward improvement throughout training.

\section{Experimental Details}
\label{app:experimental_details}
Table~\ref{tab:hyperparameters} reports the full set of hyperparameters used to train \texttt{RankGPO}. Unless otherwise specified, we instantiate \texttt{RankGPO} on the Wan2.1-T2V-1.3B backbone and train all experiments on 2 NVIDIA H200 GPUs with seed 42 for reproducibility. The policy and reference policy are realized as LoRA adapters with $rank=32$ and $\alpha=32$, applied to the attention projection modules of the frozen backbone. Group sampling is performed in bfloat16 for sampling efficiency, while loss computation is performed in float32 for numerical stability. The reference policy is updated by EMA with decay 0.95, providing a slow-moving reference that tracks training progress while remaining stable across updates. For all settings, we sample groups of 12 candidates per prompt using the deterministic flow-matching ODE sampler with 10 inference steps, guidance scale 5.0, and CFG active for the first 3 denoising steps. We use temperatures $\tau_p=\tau_q=1.0$ and restrict optimization to high-noise timesteps via $t_{\min}=800$. Training prompts are sampled from a filtered subset of VidProM \cite{wang2024vidprom,xue2025dancegrpo}. Evaluation uses 180 prompts drawn from VBench-2.0 \cite{zheng2025vbench} (10 per category across 18 categories). 

By default, HPS+CLIP experiments are trained at 512$\times$512$\times$1 for 200 steps ($\sim$2.5 hours), with regularization disabled. The combination of a stable, well-calibrated reward signal and the single-frame setting makes the unregularized ranking objective sufficient on its own. VideoAlign experiments (VQ, MQ, TA, and VQ+MQ+TA) are trained at 320$\times$480$\times$25 for 150 steps ($\sim$9.5 hours), with $\lambda_{\mathrm{prox}}=0.05$, $\lambda_{\mathrm{drift}}=0.3$. The drift penalty uses $\beta=50.0$, configured to act as a near-hard gate that penalizes degradation while leaving the ranking objective in full control of improvements. As shown in the regularization ablation (Table~\ref{tab:reg_ablation_full}), regularization is necessary in this setting to prevent the ranking objective from satisfying the within-group ordering by degrading absolute generation quality.

For the compute comparison in Table~\ref{tab:compute_cost}, DanceGRPO and RankGPO are both timed on 2 NVIDIA H200 GPUs under the corresponding HPS+CLIP and VQ+MQ+TA setups.

For fair comparison, we train DanceGRPO using the authors' default settings, modifying only the training resolution and number of inference steps to match those used by RankGPO. All other settings, including optimizer, learning rate, batch size, and SDE sampling configuration, follow the original implementation. Both methods are trained on Wan2.1
using identical reward heads and evaluation prompts.

\begin{table*}[!p]
    \centering
    \begin{tabular}{rl}
    \toprule

    \multicolumn{2}{c}{\textbf{General Setup}}\\
    \midrule
    Input Text Prompt Data & VidProM \cite{wang2024vidprom} \\
    Model & Wan-AI/Wan2.1-T2V-1.3B-Diffusers \\
    GPUs & 2 NVIDIA H200 GPUs \\
    Seed & 42 \\

    \midrule \midrule
    \multicolumn{2}{c}{\textbf{Sampling \& RL Parameters}}\\
    \midrule
    Group Size & 12 \\
    Inference Steps & 10 \\
    Guidance Scale & 5.0 \\
    CFG Active Steps & First 3 \\
    $t_{\min}$ & 800 \\
    $\tau_q$ & 1.0 \\
    $\tau_p$ & 1.0 \\
    $\beta$ & 50.0 \\
    Reference Mode & EMA \\
    Reference EMA Decay & 0.95 \\

    \midrule \midrule
    \multicolumn{2}{c}{\textbf{LoRA and Optimization Configuration}}\\
    \midrule 
    LoRA Rank & 32 \\
    LoRA $\alpha$ & 32 \\
    Dropout & 0.05 \\
    Target Modules & to\_k, to\_q, to\_v, to\_out.0 \\
    Per GPU Batch Size & 8 \\
    Learning Rate & 1e-4 \\
    Optimizer & AdamW \\
    LR Scheduler & Cosine \\
    Gradient Clipping & 0.02 \\
    Group Sampling Data Type & bfloat16 \\
    Loss Data Type & float32 \\

    \midrule \midrule
    \multicolumn{2}{c}{\textbf{Training Details (HPS+CLIP)}} \\
    \midrule
    Train Height & 512 \\
    Train Width & 512 \\
    Train Frames & 1 \\
    Train Steps & 200 \\    
    Train Time & $\sim$2.5 Hours \\
    $\lambda_{\mathrm{prox}}$ & 0.0 \\
    $\lambda_{\mathrm{drift}}$ & 0.0 \\

    \midrule \midrule
    \multicolumn{2}{c}{\textbf{Training Details (VideoAlign)}} \\
    \midrule
    Train Height & 320 \\
    Train Width & 480 \\
    Train Frames & 25 \\
    Train Steps & 150 \\    
    Train Time & $\sim$9.5 Hours \\
    $\lambda_{\mathrm{prox}}$ & 0.05 \\
    $\lambda_{\mathrm{drift}}$ & 0.3 \\

    \bottomrule
    \end{tabular}
    \caption{Full Experimental Details for Replicating Our Method}
    \label{tab:hyperparameters}
\end{table*}

\end{document}